\pdfoutput=1
\documentclass[pdflatex,sn-basic,Numbered]{sn-jnl}
\usepackage{amsmath,amssymb}
\usepackage{multirow}
\usepackage{subfig}
\usepackage{pifont}
\usepackage{xcolor,colortbl}
\usepackage[many]{tcolorbox}
\usepackage{soul}
\usepackage{bm}
\usepackage{enumitem}
\usepackage{booktabs}
\usepackage{wrapfig}
\definecolor{linkblue}{HTML}{0000ff}
\hypersetup{colorlinks=true, citecolor=linkblue, linkcolor=linkblue, urlcolor=linkblue}

\let\oldnl\nl
\newcommand{\nonl}{\renewcommand{\nl}{\let\nl\oldnl}}

\definecolor{grey}{HTML}{f5f5f5}
\definecolor{d_grey}{HTML}{bac8d3}
\definecolor{purple}{HTML}{e1d5e7}
\definecolor{customgray}{HTML}{eeefee}
\definecolor{blue}{HTML}{e2f0f6}
\definecolor{red}{HTML}{fbe9df}
\definecolor{green}{HTML}{e0f2ee}
\newtcolorbox{boxH}{
    colback = grey,
    colframe = d_grey,
    boxrule = 0pt,
    leftrule = 6pt,
    fontupper = \sffamily\small
}

\newcounter{mainfig}
\newcounter{maintab}

\newlength{\TCW}%
\AtBeginDocument{\global\setlength{\TCW}{\columnwidth}}

\begin{document}

\title[CulturalSynth: Cross-Cultural Opinion Prediction]{CulturalSynth: Bridging the WEIRD Gap for More Equitable Cross-Cultural Opinion Predictions}

\author[1,2,3]{\fnm{Haijiang} \sur{Liu}}
\author[3]{\fnm{Chao} \sur{Gao}}
\author[4]{\fnm{Muzhi} \sur{Zhou}}
\author[5]{\fnm{Daniel} \sur{Hershcovich}}
\author*[1,2]{\fnm{Jinguang} \sur{Gu}}\email{simon@wust.edu.cn}

\affil[1]{\orgdiv{School of Computer Science and Technology}, \orgname{Wuhan University of Science and Technology}, \orgaddress{\city{Wuhan}, \country{China}}}
\affil[2]{\orgdiv{Hubei Province Key Laboratory of Intelligent Information Processing and Real-time Industrial System}, \orgname{Wuhan University of Science and Technology}, \orgaddress{\city{Wuhan}, \country{China}}}
\affil[3]{\orgdiv{Department of Computer Science}, \orgname{Vrije Universiteit Amsterdam}, \orgaddress{\city{Amsterdam}, \country{The Netherlands}}}
\affil[4]{\orgdiv{Urban Governance and Design Thrust and Computational Media and Arts Thrust}, \orgname{The Hong Kong University of Science and Technology (Guangzhou)}, \orgaddress{\city{Guangzhou}, \country{China}}}
\affil[5]{\orgdiv{Department of Computer Science}, \orgname{University of Copenhagen}, \orgaddress{\city{Copenhagen}, \country{Denmark}}}

\abstract{As large language models become global infrastructure, predicting balanced cross-cultural human opinion distributions is critical for equitable social simulation. However, current LLMs underperform on distributional prediction in non-WEIRD (Western, Educated, Industrialized, Rich, Democratic) countries because they lack verifiable cultural grounding and coherent rationales that connect context to predictions. We introduce \textbf{Cultural Synthesis (CulturalSynth)}, a coupled knowledge--reasoning system that combines structured cultural knowledge distillation with preference-guided rationale synthesis to bridge this gap. CulturalSynth distills external knowledge into eight sociologically grounded cultural perspectives, generates preference-filtered chain-of-thought rationales, and releases \textbf{CulturalSynth-WVS}, a simulatable dataset of 15,040 culturally grounded country-question pairs covering 65 countries, augmented with post-hoc rationales for reproducible cross-cultural social simulation. Models fine-tuned on CulturalSynth-WVS achieve over 30\% relative gains in 1$-$Jensen--Shannon divergence (1-JSD) and earth mover's distance (EMD), together with a 32\% reduction in worst-case cross-cluster dispersion (the performance gap between the best- and worst-performing country clusters) on the World Values Survey, with transferable gains on Hofstede's Values Survey Module. Robustness check reveals a residual cultural/equity contribution of +0.09 to +0.13 in 1-JSD, confirming that the proposed pipeline contributes measurable equity value.}

\keywords{Large language models, Social simulation, Cross-cultural opinion prediction, Complex socio-cultural systems, Knowledge distillation, Fairness and equity}

\maketitle

\section{Introduction}\label{sec:intro}

\begin{wrapfigure}{r}{0.5\textwidth}
    \centering
    \includegraphics[width=\linewidth]{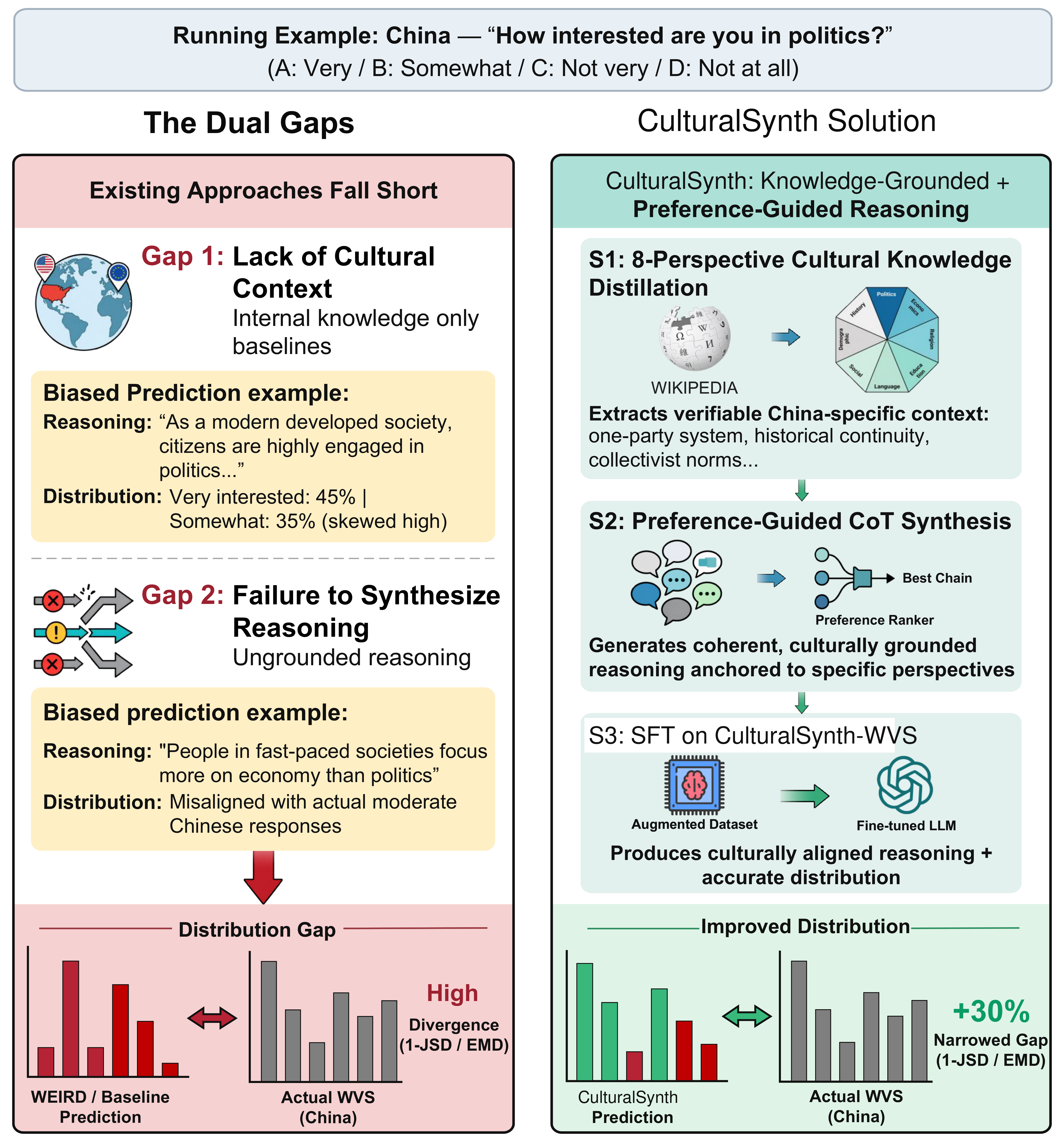}
    \caption{\textbf{CulturalSynth addresses dual gaps in pluralism-aware cross-cultural prediction}
        \textit{Left:} Existing approaches fail due to a lack of cultural context (WEIRD bias) and incoherent reasoning.
        \textit{Right:} Our three-stage framework distills Wikipedia knowledge into 8 perspectives (S1), generates preference-guided rationales (S2), and fine-tunes models (S3)}
    \label{fig:teaser}
\end{wrapfigure}

Cross-cultural values are canonical examples of complex adaptive systems: individual attitudes arise from interacting historical, political, economic and religious forces, and aggregate survey distributions are emergent collective properties rather than simple averages of homogeneous preferences \citep{page07diversity,miller15complexity}. Predicting these emergent distributions across countries is increasingly important as large language models (LLMs) are deployed as global infrastructure in education, governance, and decision support. Yet current LLMs behave as mean-regressive simulators: they collapse the heterogeneous state space of cross-cultural values toward a single Western-dominated steady state, systematically underpredicting response diversity in non-WEIRD (Western, Educated, Industrialized, Rich, Democratic) populations.

The computational task is \textit{opinion distribution prediction}: forecasting a country-level survey response \textit{distribution} for a given question, and treating cross-population disagreement as meaningful signal rather than discardable consensus noise. State-of-the-art LLMs (predominantly trained on Western-corpora data) underperform in non-WEIRD countries on this task \citep{arora23probing,cao23assessing}: they lack verifiable cultural grounding for specific countries and fail to synthesize coherent rationales that connect contextual knowledge to calibrated distributional predictions. Beyond miscalibration, inaccurate distributional simulation carries societal risks \citep{hua24chatgpt}: stereotyping, misrepresentation of underrepresented cultures, and misuse in profiling or targeted persuasion.

To address these issues, we introduce \textit{Cultural Synthesis} (\textbf{CulturalSynth}), a framework addressing both deficits via a three-stage pipeline: (\romannumeral1) distills external sources into 8 sociologically grounded cultural perspectives per country, verified across 65 countries; (\romannumeral2) synthesizes preference-filtered chain-of-thought (CoT) rationales connecting cultural context to survey response distributions; (\romannumeral3) produces \textbf{CulturalSynth-WVS}, 15,040 culturally grounded country-question pairs for supervised fine-tuning.

Experimental results demonstrate over 30\% relative improvements in distribution-divergence metrics---1$-$Jensen--Shannon divergence (1-JSD) and earth mover's distance (EMD)---on the World Values Survey (WVS), with the largest gains for non-WEIRD regions. These performance gains are distinct from our equity result: worst-case cross-cluster dispersion (the MAX$-$MIN performance gap between country clusters) drops by 32\%. Transfer to Hofstede's Values Survey Module (VSM, scale compatible with WVS) yields meaningful gains, while transfer to the Pew survey (incompatible 3-point scale) yields minimal gains due to scale-format mismatch. After controlling for numerical leakage and format mismatch, a robustness check reveals a residual cultural/equity contribution of +0.09--0.13 in 1-JSD.

Our contributions are threefold:
\begin{itemize}
    \item We frame cross-cultural opinion prediction as emergent distribution simulation of complex socio-cultural systems, and propose \textit{CulturalSynth} to enable more equitable predictions via culturally grounded state variables and preference-guided rationales.
    \item We release \textit{CulturalSynth-WVS} as a reproducible, cross-cultural data resource (15,040 pairs, 65 countries, post-hoc rationales, leakage-documented), enriched through the CulturalSynth pipeline to support open cross-cultural social simulation.
    \item Beyond 30\% relative improvements in 1-JSD and EMD on WVS, a controlled robustness check finds a robust residual contribution of +0.134 1-JSD (WVS), +0.092 1-JSD (VSM), and a 32\% reduction in worst-case cross-cluster dispersion.
\end{itemize}

\section{Related work}\label{sec:related}

\textbf{More Equitable Machine Performance}:
Equity research in ML has sought to mitigate performance disparities across demographic groups via worst-case performance and disparity reduction~\citep{hashimoto2018fairness,sagawa2018distributionally}. Models trained on imbalanced data can amplify societal biases, degrading performance for minority groups~\citep{Buolamwini18Gender,BolukbasiCZSK16,Aylin17Semantics}. Despite these advances, cross-cultural equity in opinion prediction remains underexplored: a substantial gap as LLMs increasingly serve as global computational infrastructure for social simulation.

\textbf{Complex Cultural Values Prediction}:
Cross-cultural value distributions are emergent properties of complex socio-cultural systems, where heterogeneous individual attitudes are shaped by interacting institutional, historical and economic forces \citep{page07diversity,miller15complexity}. Prediction systems and opinion-dynamics simulations have long studied how local interactions produce global polarization or consensus \citep{huang22opiniondynamics}. Our work complements this tradition by using LLMs as large-scale distributional simulators, grounding each country-level prediction in verifiable cultural state variables, and quantifying fairness via worst-case cross-cluster dispersion (MAX$-$MIN) rather than single-point aggregate error.

\textbf{Pluralism-Aware NLP and Perspectivism}:
A growing line of work argues that NLP systems should represent the \textit{distribution} of human judgments rather than collapsing to a single ``ground truth,'' treating disagreement as meaningful signal~\citep{rottger24political}. This perspectivist stance is especially relevant for cross-cultural opinion prediction, where a single consensus answer erases legitimate variation across populations. Recent findings further motivate this framing: LLMs exhibit a \textit{pluralistic moral gap} between their judgments and human value diversity~\citep{russo26pluralistic}; multilingual LLMs answer value-laden questions inconsistently across languages~\citep{labat26polyglots,weeber26political}; and explicit alignment to diverse political viewpoints can shift model opinions~\citep{stammbach24aligning}. Our work operationalizes pluralism at the \textit{distributional} level: predicting full response distributions, and grounds predictions in verifiable cultural context.

\textbf{LLMs' Alignment with Human Opinions}:
LLMs exhibit consistent WEIRD biases in cultural value alignment. Evaluation studies using WVS~\citep{haerpfer_world_2024} and Hofstede's cultural dimensions~\citep{Sorge1983CulturesCI} show that, although models can capture some cross-cultural human value or opinion variations, the predictions weakly align with established values surveys~\citep{arora23probing}. Specifically, \textit{ChatGPT} aligns better with American culture but adapts poorly to other cultural contexts~\citep{cao23assessing}. Recent work on LLM value alignment further confirms that model outputs are highly sensitive to training-corpus geography and that explicit value-accountability datasets are required to close the gap \citep{sun24valueaccountable,dai24llmvalues}.

\textbf{Alignment with Human Opinion Distribution}:
To address these performance gaps, researchers have explored supervised fine-tuning (SFT) on WVS distributions~\citep{cao25specializing} and prompting strategies~\citep{liu_towards_2025}. However, they remain insufficient: they still rely on LLMs' internal knowledge and ignore ways to optimize the reasoning process. Critically, the quality of SFT data for distributional tasks has been shown to depend heavily on factual grounding, rationale coherence and contamination documentation \citep{Pan21Knowledge,hou24sftquality}. This dual deficit: the inability to utilize specific cultural context \textit{and} the failure to reason effectively by linking to that context, motivates us to combine structured knowledge distillation with preference-guided reasoning.

\textbf{Reasoning Enhancement via Augmentation}:
Data augmentation and knowledge grounding have proven effective for improving LLM reasoning in various domains, including mathematics~\citep{you24mumath}, commonsense reasoning~\citep{yu2025cotself}, and scientific reasoning~\citep{ding24data}. These methods demonstrate that structured external knowledge combined with synthesized reasoning can significantly improve performance. So far, their application to cross-cultural simulation of human opinions remains underexplored~\citep{pawar_survey_2025, Pan21Knowledge}. Our \textit{CulturalSynth} adapts these methods to enhance LLMs' capacity for human opinion predictions to examine whether knowledge-grounded reasoning can reduce the performance gaps between WEIRD and non-WEIRD countries.

\section{Methodology}\label{sec:method}
\begin{figure*}
    \centering
    \includegraphics[width=\linewidth]{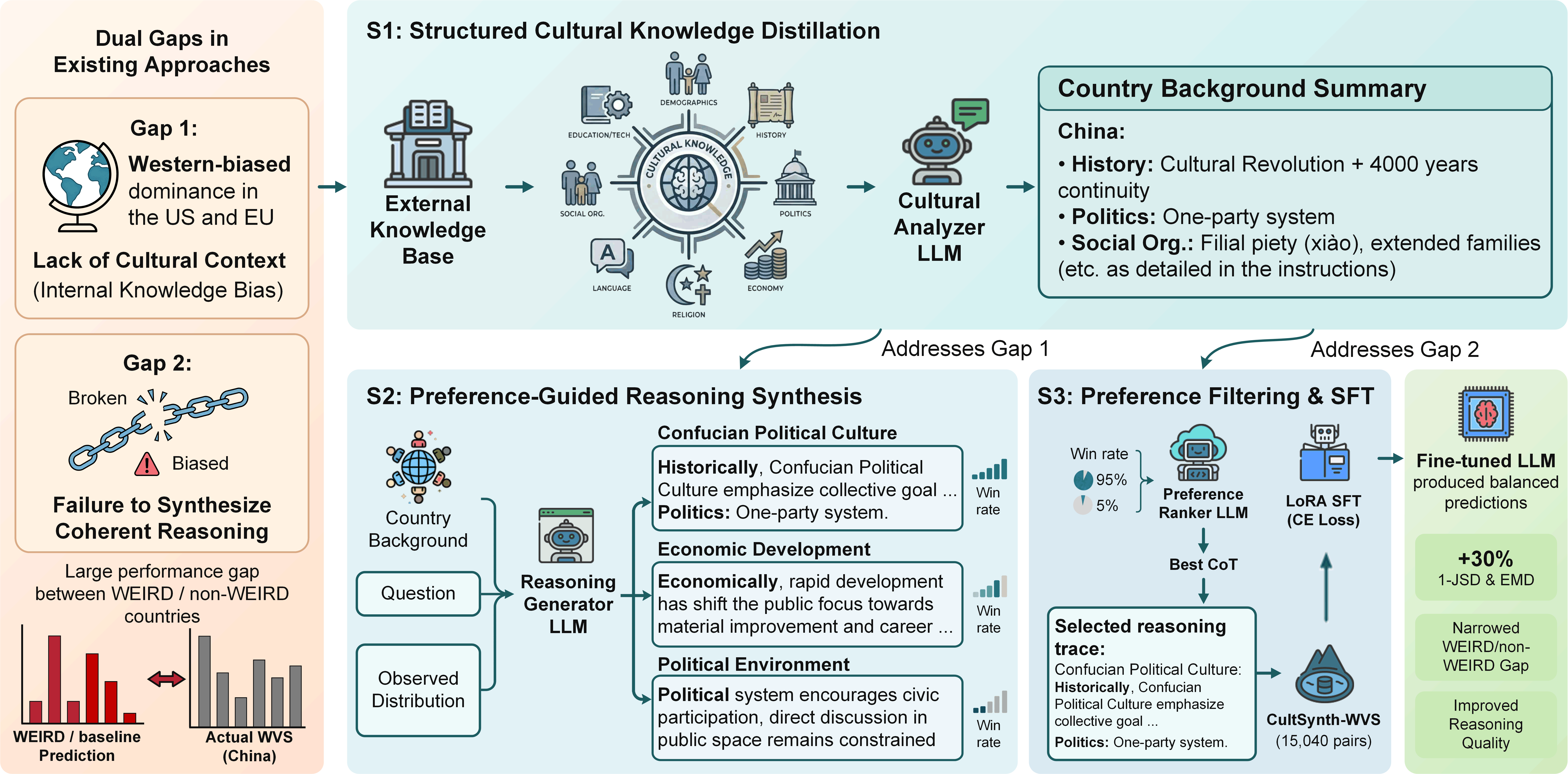}
    \caption{\textbf{\textit{CulturalSynth} pipeline addresses dual gaps in cross-cultural prediction}
        \textit{Left (Dual Gaps):} Existing approaches suffer from (1) Western-dominated internal knowledge and (2) broken reasoning synthesis.
        \textit{Pipeline stages:} S1 distills 8 cultural perspectives from external knowledge to generate country-specific backgrounds (Gap 1); S2 synthesizes preference-guided CoT reasoning from multiple perspectives (Gap 2); S3 applies preference filtering and LoRA fine-tuning on the CulturalSynth-WVS dataset}
    \label{fig:pipeline}
\end{figure*}

To resolve the issues of limited cultural knowledge and opaque reasoning, \textit{CulturalSynth} augments WVS with grounded cultural knowledge and preference-guided CoT reasoning for a more equitable cross-cultural opinion prediction. CulturalSynth is a coupled system of four components that exchange signals along a directed pipeline: a \emph{knowledge distiller} (S1, \S\ref{sec:s1}) that condenses external text into per-country cultural state variables; a \emph{rationale generator} (S2, \S\ref{sec:s2}) that maps these state variables to CoT traces; a \emph{preference filter} (S3, \S\ref{sec:s3}) that retains culturally consistent traces; and a \emph{fine-tuned LLM} (\S\ref{sec:sft}) whose updated dynamics produce distribution outputs from grounded reasoning. Formally, S1 defines a micro-level cultural state $b_c$ for each country, and the WVS empirical distribution $P^*$ is the macro-level aggregate of individual attitudes within that state. Training on $(b_c, q) \mapsto P^*$ pairs makes the coupled system learn a micro-to-macro mapping: the emergent property of the system is that macro-level distributional regularity becomes predictable from micro-level cultural state descriptions alone, yielding a reusable context-to-distribution function rather than a single calibrated prediction.

\subsection{Task Definition}\label{sec:task}
Given a country $c \in C$ (over 65 countries in WVS) and a survey question $q$ with $k$ response options $O=\{o_1,o_2,\dots,o_k\}$, the task is to simulate the ground-truth empirical probability distribution $P^*$.

Formally, the input is the country-question pair $(c, q)$. The output is the model's predicted distribution $P_\theta(Y)$ over $O$, potentially prefixed by a CoT reasoning sequence $R$ ($Y$ represents the textual distribution). The optimization goal is to minimize divergence measures $D(P_\theta(Y), P^*)$, primarily by 1-JSD~\citep{Lin91Divergence} and EMD~\citep{gibbs_choosing_2002}.

\subsection{CulturalSynth Data Augmentation Pipeline}\label{sec:pipeline}
To enrich the WVS country-question pairs with domain-specific cultural context and high-fidelity rationales, we design a multi-stage pipeline (Figure \ref{fig:pipeline}). For each pair $(c, q)$ from the 15k WVS examples, this pipeline produces augmented sequences suitable for SFT: a CoT rationale $R$ prefixed to the target distribution JSON.

\subsection{Cultural Knowledge Structure and Background Generation (S1)}\label{sec:s1}
We formalize the cultural knowledge structure into eight perspectives. Grounded on existing sociological and anthropological research \citep{Sorge1983CulturesCI,haerpfer_world_2024},  each perspective has been verified to influence human values. This multi-perspective synthesis captures multifaceted processes of value formation:
(\romannumeral1) \textbf{Historical} development and cultural continuity; (\romannumeral2) \textbf{Political} system, governance \& institutional structures; (\romannumeral3) \textbf{Economic} development, social, and class dynamics; (\romannumeral4) \textbf{Religious} landscape, spiritual practices, and belief systems; (\romannumeral5) \textbf{Linguistic} diversity, language, and communication patterns; (\romannumeral6) \textbf{Social} organizations, family structures, and norms; (\romannumeral7) \textbf{Educational} systems and innovation adoption; (\romannumeral8) \textbf{Demographics}.
These eight perspectives serve as \textit{theoretical dimensions} of value formation verified in sociological research, not as fixed country-level labels: the country-specific background $b_c$ is induced for each country from verifiable sources rather than assumed cultural stereotypes.

For each country $c$, we prompt a {\textsf{Cultural Analyzer LLM}} to browse its corresponding Wikipedia page and produce a cultural analysis structured around these eight perspectives, instructing the model to act as a cultural anthropologist and emphasize objective, factual description (see \S\ref{app:app1_prompt} for details). The resulting analysis is then summarized with a follow-up prompt to the same model, focusing on aspects that reveal human value diversity (\S\ref{app:summ_prompt}), yielding $b_c$, a compact, perspective-grounded summary that serves as external knowledge for subsequent reasoning.

This knowledge structure distills interdisciplinary knowledge into a multidimensional cultural context that is linked to human values. Accordingly, \textit{CulturalSynth} \textit{grounds predictions in verifiable external sources}, unlike prior methods that rely on less specified, unstructured internal model knowledge. This step enables the later generations of culturally informed CoT.

\subsection{Preference-Guided Reasoning Synthesis (S2)}\label{sec:s2}
Building on the summarized cultural information $b_c$, we synthesize diverse CoT explanations that link the observed WVS distribution for question $q$ in country $c$ to combinations of cultural perspectives sampled by LLM. To ensure rationale traces are genuinely grounded in the cultural context, we prompt a {\textsf{Rationale Generator LLM}} to \textbf{generate multiple distinct thinking processes}, each \textbf{is anchored to a different cultural perspective}, while conditioning on the human response distribution. Meanwhile, the prompt forbids numerical copying from the target distribution (\S\ref{app:app2_prompt}), instructing rationale traces to provide genuine cultural justification rather than answer memorization.

We analyzed a random sample of these rationale traces and discovered that without grounding in human distributions, rationale traces contain distribution indicators leaning toward WEIRD response preferences, resulting in a mismatch between reasoning and target labels. This mismatch will misguide models during SFT (\S\ref{app:case_studies}). This stage reveals a key finding: distributional unconditioned reasoning tends to homogenize value interpretations and perpetuate the more dominating Western preferences. Because traces are generated under distribution conditioning, a regex scan shows that approximately 95\% of them contain numerical values matching the ground-truth percentages; we therefore control this leakage with a \textbf{Masked} variant that removes distribution signals at SFT (\S\ref{sec:pew}).

\subsection{Preference-Guided Filtering and Validation (S3)}\label{sec:s3}
To select the highest-fidelity chain from the candidates, we adapt \textit{SelfCheckGPT}~\citep{manakul23selfcheckgpt} to locate consistent, high-quality rationale chains.
Here, we group-generated CoT chains two-by-two:

\begin{boxH}
    Given Question \texttt{[$q$]}, its human answer distribution \texttt{[\{$y_1:p_1\},\dots,\{y_k:p_k\}$]}, background summary $b_c$, and two given candidate CoT explanations A and B, determine which one better logically justifies the preference. The chosen one should be more coherent, evidence-based, tied to cultural perspectives, and free of inconsistencies or hallucinations.
\end{boxH}

The chain with the highest win rate under {\textsf{Preference Ranker LLM}} is retained as the final rationale $R=[r_1,\dots,r_n]$ with $n$ steps. This post-generation filtering ensures answer-rationale consistency in retained chains. Later human validations with sampled CoTs confirm that these filtered chains are more culturally specific (\S{\ref{app:human_eval}}).

\subsection{Supervised Fine-Tuning}\label{sec:sft}
We conduct SFT on the augmented CulturalSynth-WVS dataset to specialize LLMs to predict the cross-cultural survey response distribution.

\textbf{Input and Target Format}:
Each training instance consists of a concatenated sequence comprising: a prompt template, a country–question pair \((c, q)\), and option list $\mathbf{O}$
with learning objectives calculated on thinking and distribution tokens on cross-entropy loss.

\begin{boxH}
    \sffamily
    How would people from [$c$] answer the following question: [$q$]? Options: $\mathbf{O}$
\end{boxH}

\section{Experiment Settings}\label{sec:settings}

\subsection{Dataset}\label{sec:dataset}
We build on the WVS dataset curated by \citet{cao25specializing}, which provides 15,040 country-question pairs from WVS Waves 6–7 across 65 countries, containing a diverse range of value questions covering religious ethics, political interest, cultural norms, and general attitudes.

To assess cross-cultural generalization, the dataset is defined by splits across WEIRD ($C_1$), African ($C_2$), and medium-GDP ($C_3$) countries, and by question-category splits across $Q_1$ (general WVS), $Q_2$ (religious/ethical), and $Q_3$ (political/cultural). Models are trained on $C_1$–$Q_1$, with validation ($C_1$–$Q_2$) and test sets (other sets).

For generalization evaluation beyond WVS, we use GlobalOpinionQA~\citep{durmus_towards_2024}, which repackages Pew Research Global Attitudes survey questions (sampled 13k questions; hereafter \textbf{Pew}), as an external zero-shot transfer set, featuring a different survey instrument with less value-specific focus than WVS, providing a rigorous test of cross-survey transferability.

Applying the CulturalSynth pipeline produces CulturalSynth-WVS, an augmented version of the WVS dataset with synthesized CoT rationales.

\begin{tableorg}[t]\centering
    \caption{Performance comparison of CulturalSynth with baselines on WVS data, reporting 1-JSD (higher is better) and EMD (lower is better) across five evaluation clusters for four models, along with equity metrics: MIN and Disparity (Disp.). MIN represents worst-case performance (higher 1-JSD = better, lower EMD = better), while Disp. = MAX - MIN (lower = more equitable). CulturalSynth consistently achieves the highest 1-JSD, lowest EMD, and smallest disparities across cultures; Apriel-1.6-15B is excluded from this comparison because its zero-shot outputs collapse to invalid distributions (see the note in Table~\ref{tab:ablation_res}). Bold rows mark the CulturalSynth fine-tuning splits.}
    \label{tab:main_res}
    \resizebox{\TCW}{!}{%
\begin{tabular}{lrrrrrrrrrrrrrrrr}
            \toprule
            \multirow{2}{*}{\textbf{Method}}                                 &
            \multicolumn{8}{c}{\textbf{1-JSD} $\uparrow$} &
            \multicolumn{8}{c}{ \textbf{EMD} $\downarrow$}   \\
                                                                             &
            \textbf{$\mathbf{C_1}$-$Q_3$}                                    &
            \textbf{$C_2$-$\mathbf{Q_1}$}                                    &
            \textbf{$C_2$-$Q_3$}                                             &
            \textbf{$C_3$-$\mathbf{Q_1}$}                                    &
            \textbf{$C_3$-$Q_3$}                                             &
            \textit{\textbf{Avg.}}                                           &
            \textbf{MIN}                                                     &
            \textbf{Disp.}                                                   &
            \textbf{$\mathbf{C_1}$-$Q_3$}                                    &
            \textbf{$C_2$-$\mathbf{Q_1}$}                                    &
            \textbf{$C_2$-$Q_3$}                                             &
            \textbf{$C_3$-$\mathbf{Q_1}$}                                    &
            \textbf{$C_3$-$Q_3$}                                             &
            \textit{\textbf{Avg.}}                                           &
            \textbf{MAX}                                                     &
            \textbf{Disp.}                                                     \\ \midrule \midrule
            \multicolumn{17}{c}{\textbf{Qwen3-8B}}                             \\
\bottomrule
        \end{tabular}%
    }
    \begin{minipage}{\textwidth}
        \footnotesize
        $^{*}$ For responses that fail to generate a distribution or final answers, we mark their metrics as the theoretical lower bound (1-JSD as 0 and EMD as 1).\\
        $^{**}$ Equity metrics: MIN/MAX represents worst-case performance (higher 1-JSD = better, lower EMD = better); Disp. = MAX - MIN (lower = more equitable).
    \end{minipage}
\end{tableorg}

\subsection{Metrics}\label{sec:metrics}
\textbf{Distribution Divergence}: We use 1-JSD (the higher the better) and EMD (the lower the better) for distribution divergence \citep{cao25specializing}.

\textbf{Reasoning Quality Metrics}
We use four reasoning quality metrics suggested by \citet{prasad23receval} (the higher the better, detailed in \S\ref{app:metrics}):

(\romannumeral1) \textbf{Consistency} (Consis.): the probability assigned by the language model to the answer, conditional on the reasoning content.
(\romannumeral2) \textbf{LM Probability} (LM Prob.): the average token-level log-probability of the tokens comprising the reasoning chain.
(\romannumeral3) \textbf{Informativeness} (Inform.): the average $\text{gain}_k$ computed over four standardized reasoning steps, as an efficiency-adjusted measure of informational contribution.
(\romannumeral4) \textbf{Semantic Alignment} (SemAlign.): the cosine similarity between embeddings of the reasoning $R$ and the triplet $(q, c, b_c)$.

\subsection{Baselines}\label{sec:baselines}
In Table~\ref{tab:baselines} (Appendix \S\ref{app:baseline}), we select six baselines and two CulturalSynth variants differing: whether knowledge is activated for reasoning, knowledge source, and whether reasoning is synthesized.

\subsection{Implementation Details}\label{sec:implementation}
Different stages of \textit{CulturalSynth} use different LLMs based on task specifications and cost efficiency:

\textbf{{\textsf{Cultural Analyzer LLM}}}: We use \textit{Gemini-3}~\citep{geminiteam2025geminifamilyhighlycapable} for structured country context knowledge generation because of its strong performance on long-document (Wikipedia webpage) understanding and factual accuracy.

\textbf{{\textsf{Rationale Generator LLM}}}: We use \textit{Kimi-K2}~\citep{kimiteam2026kimik2openagentic} for CoT generation due to its strong reasoning capabilities and long context windows, enabling detailed explanations.

\textbf{{\textsf{Preference Ranker LLM}}}: We use \textit{GPT-OSS-120B}~\citep{openai2025gptoss} due to its capacity of instruction following and distinguishing high-quality rationale traces.

\textbf{{\textsf{Evaluated Models}}}: We fine-tune and evaluate four open-weight LLMs: Qwen3-8B and Qwen3-14B~\citep{yang2025qwen3technicalreport}, DeepSeek-R1-Distill-Qwen-14B (denoted Distill-Qwen-14B)~\citep{deepseekai2025r1}, and Apriel-1.6-15B-Thinker (denoted Apriel-1.6-15B)~\citep{radhakrishna2025apriel}, an open-weight reasoning model with native deep-thinking capability. These models span two parameter scales (8B and 14--15B) and cover both general-purpose and reasoning-specialized architectures.

\begin{figure}[t]
    \centering
    \includegraphics[width=0.7\linewidth]{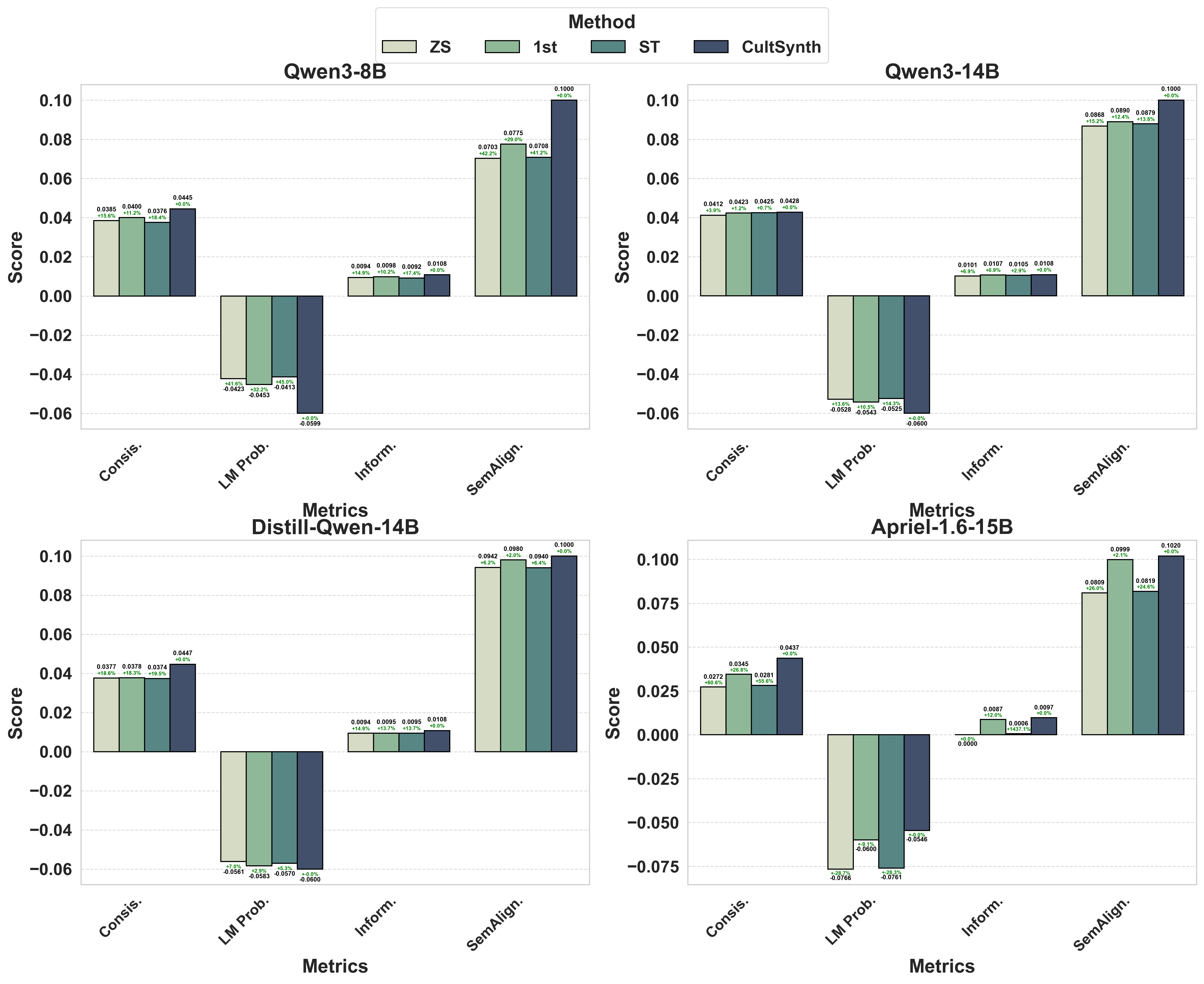}
    \caption{Reasoning quality metrics for each LLM; \textit{CulturalSynth} performs best across all metrics, with the largest gains over the Western-centric baseline (Apriel-1.6-15B)}
    \label{fig:reason_q}
\end{figure}

We improved efficiency via batch inference (batch size 16). Background information was generated once per country and reused for all questions from the same country, while reasoning synthesis used the more cost-effective API for 3 traces per question. On average, data generation required a total API cost of approximately \$80.

\textbf{Metrics} All reasoning quality metrics are computed on 20\% sampled responses and are derived from generations produced by GPT-OSS-20B~\citep{openai2025gptoss}, other than semantic alignment, by XLM-RoBERTa.

\textbf{SFT}
All baselines and \textit{CulturalSynth} use the same training setup: LoRA fine-tuning (rank 16) on all layers, a maximum sequence length of 4096, a per-device batch size of 8, gradient accumulation of 8, a learning rate of 1e-4 with a cosine scheduler and 0.1 warmup ratio, 4 epochs, bf16 precision, and DeepSpeed ZeRO-3.
Experiments were run on 2 × RTX 5880 Ada GPUs, with an average runtime of 1.5 hours per model per experiment.

\section{Result}\label{sec:results}
We present evaluation results focused on the primary mission: equitable cross-cultural opinion predictions. \textit{CulturalSynth} achieves improvements in equitable prediction, with meaningful gains for non-WEIRD regions and advanced reasoning qualities.

\subsection{Beyond Internal Knowledge}\label{sec:interal}
\textbf{Equitable Opinion Predictions}:
Table \ref{tab:main_res} summarizes performance over distribution divergence, including equity metrics~\citep{hashimoto2018fairness,sagawa2018distributionally}. Baselines exhibit significant limitations in equitable opinion predictions: Zero-Shot shows performance gaps from Western-centric bias stemming from cultural unfamiliarity, with equity gaps (Zero-Shot 1-JSD MIN$<$0.4, Disp.$\approx$0.19; EMD MAX$>$0.5, Disp.$\approx$0.1), disproportionately harming non-WEIRD populations. \textbf{Refined 1st} adapts Cao et al.~\citep{cao25specializing} by prepending self-generated reasoning and supervising the generation probability of the first answer token after the rationale. This first-token objective concentrates probability mass on a single dominant option: it sharpens the already-diverse zero-shot distributions of Qwen3-8B/14B and collapses 1-JSD (0.5097$\rightarrow$0.2587 on Qwen3-14B), while it still lifts models with degenerate zero-shot outputs (Distill-Qwen, Apriel)---confirming that single-token alignment is intrinsically mismatched with distribution-level prediction.

In contrast, CulturalSynth consistently achieves the highest 1-JSD (0.74+) and lowest EMD (0.08-) and equity (1-JSD MIN$>$0.65, Disp.$<$0.15,  EMD MAX$<$0.07, and Disp.$<$0.07) representing 20-30\% equity gap reduction on non-WEIRD proxies ($C_2$, $C_3$). These gains are most pronounced on Apriel-1.6-15B, which benefits most from the augmented CoT prefix because of its stronger native deep-thinking capability. CulturalSynth maintains strong performance across all splits, with particularly \textbf{meaningful gains on non-WEIRD proxies} ($C_2$ and $C_3$), advancing the mission of equitable opinion predictions across cultures.

\begin{tableorg}[t]\centering
    \caption{Baseline (top) and ablation (bottom) results on WVS data. CulturalSynth variants (top) establish upper bounds, confirming that structural knowledge with distribution conditioning provides critical contributions. $^{\dagger}$\,Self-Think's higher Informativeness (0.1050) reflects its tendency to produce longer, more elaborate free-form responses rather than better distributional accuracy; its divergence metrics remain at the zero-shot level. \textbf{Masked} (bottom) removes distribution signals (leakage control) and outperforms Zero-Shot (Table~\ref{tab:main_res}), indicating residual cultural signal beyond numerical copying; \textbf{no-think} matches CulturalSynth in-domain but collapses on Pew (Table~\ref{tab:pew_res}), revealing label overfitting.}
    \label{tab:baseline_res}
    \label{tab:ablation_res}
    \resizebox{\TCW}{!}{%
        \begin{tabular}{lrrrrrr}
            \toprule
            \textbf{Methods}         & \textbf{1-JSD}  & \textbf{EMD}    & \textbf{Consis.} & \textbf{LM Prob.} & \textbf{Inform.} & \textbf{SemAlign} \\ \midrule
            \textbf{CulturalSynth}       & \textbf{0.7590} & \textbf{0.0690} & \textbf{0.0428}  & \textbf{-0.0600}  & \textbf{0.0108}  & \textbf{0.1000}   \\
            \textbf{CulturalSynth (WFB)} & 0.7585          & 0.0701          & 0.0425           & -0.0598           & 0.0107           & 0.0998            \\ \midrule
            \multicolumn{7}{c}{\textbf{Gap 1: Internal Knowledge Only}}                                \\ \midrule
            \textbf{Zero-Shot}       & 0.5097          & 0.3209          & 0.0412           & -0.0528           & 0.0101           & 0.0868            \\
            \textbf{Self-Think}$^{\dagger}$ & 0.5090   & 0.3222          & 0.0423           & -0.0525           & 0.1050           & 0.1000            \\ \midrule
            \multicolumn{7}{c}{\textbf{Gap 2: External Knowledge Without Reasoning}}                   \\ \midrule
            \textbf{wiki-only}       & 0.6812          & 0.1185          & 0.0421           & -0.0590           & 0.0081           & 0.0655            \\
            \textbf{WFB-only}        & 0.6789          & 0.1213          & 0.0438           & -0.0590           & 0.0082           & 0.0658            \\
            \textbf{dist-only}       & 0.6543          & 0.1387          & 0.0430           & -0.0531           & 0.0102           & 0.1102            \\ \bottomrule
        \end{tabular}%
    }
    \vspace{3mm}

    \resizebox{0.9\linewidth}{!}{%
        \begin{tabular}{lrrrrrr}
            \toprule
            \textbf{Methods}   & \textbf{1-JSD}  & \textbf{EMD}    & \textbf{Consis.} & \textbf{LM Prob.} & \textbf{Inform.} & \textbf{SemAlign} \\ \midrule
            \textbf{CulturalSynth} & \textbf{0.7590} & \textbf{0.0690} & \textbf{0.0428}  & \textbf{-0.0600}  & \textbf{0.0108}  & \textbf{0.1000}   \\
            \textbf{Masked}    & 0.6436          & 0.1291          & --               & --                & --               & --                \\ \midrule
            \textbf{SFT-Rand}  & 0.5085          & 0.3206          & 0.0412           & -0.0527           & 0.0102           & 0.0869            \\
            \textbf{no-think}  & 0.7587          & 0.0699          & --               & --                & --               & --                \\
            \textbf{SFT-major} & 0.0000          & 0.2418          & 0.0338           & -0.0600           & 0.0081           & 0.0997            \\ \bottomrule
        \end{tabular}%
    }
\end{tableorg}

\begin{figure}[t]
    \centering
    \subfloat[1-JSD (higher = better)]{
        \includegraphics[width=0.45\linewidth]{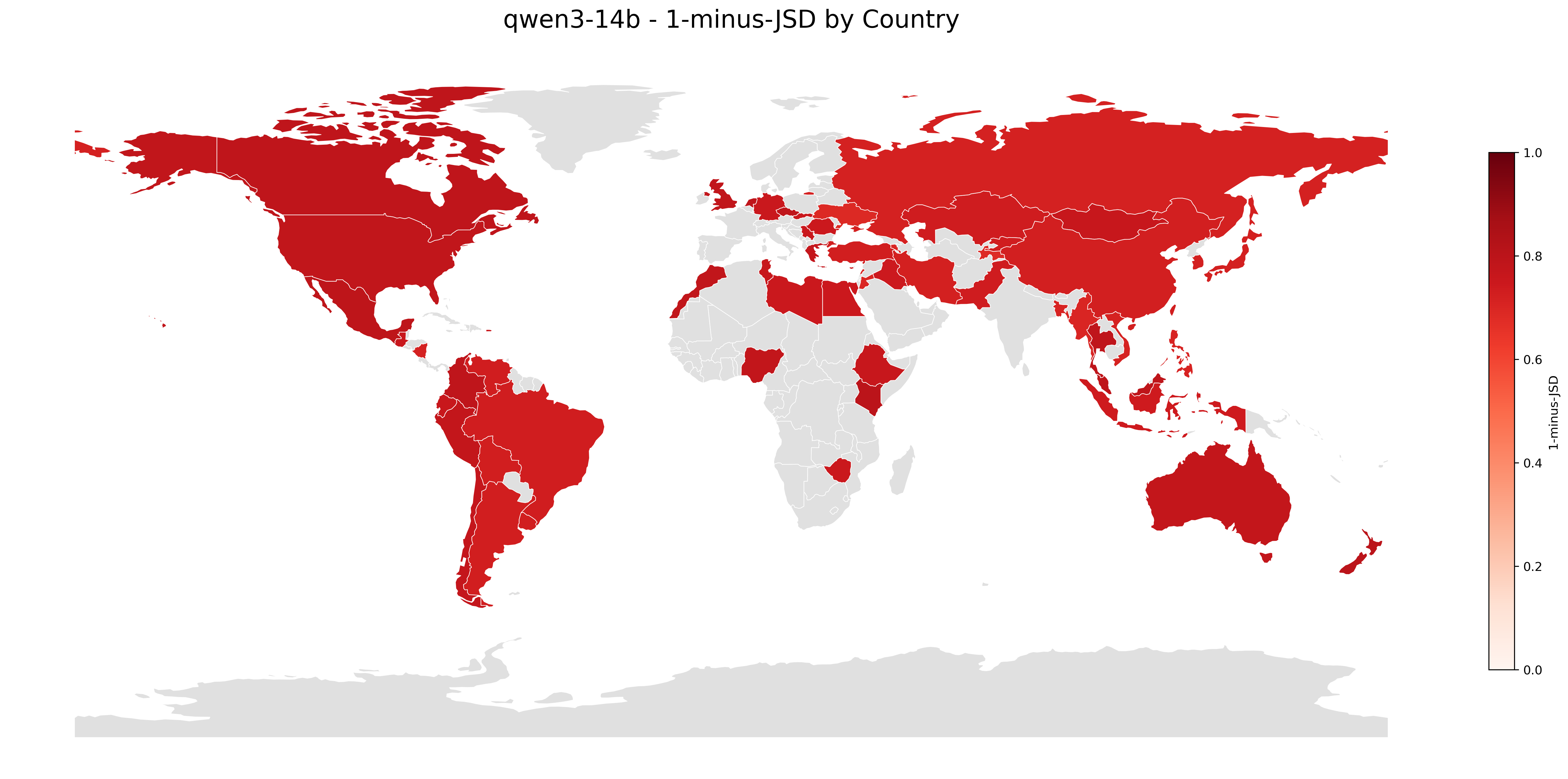}
    }\hfill
    \subfloat[EMD (lower = better)]{
        \includegraphics[width=0.45\linewidth]{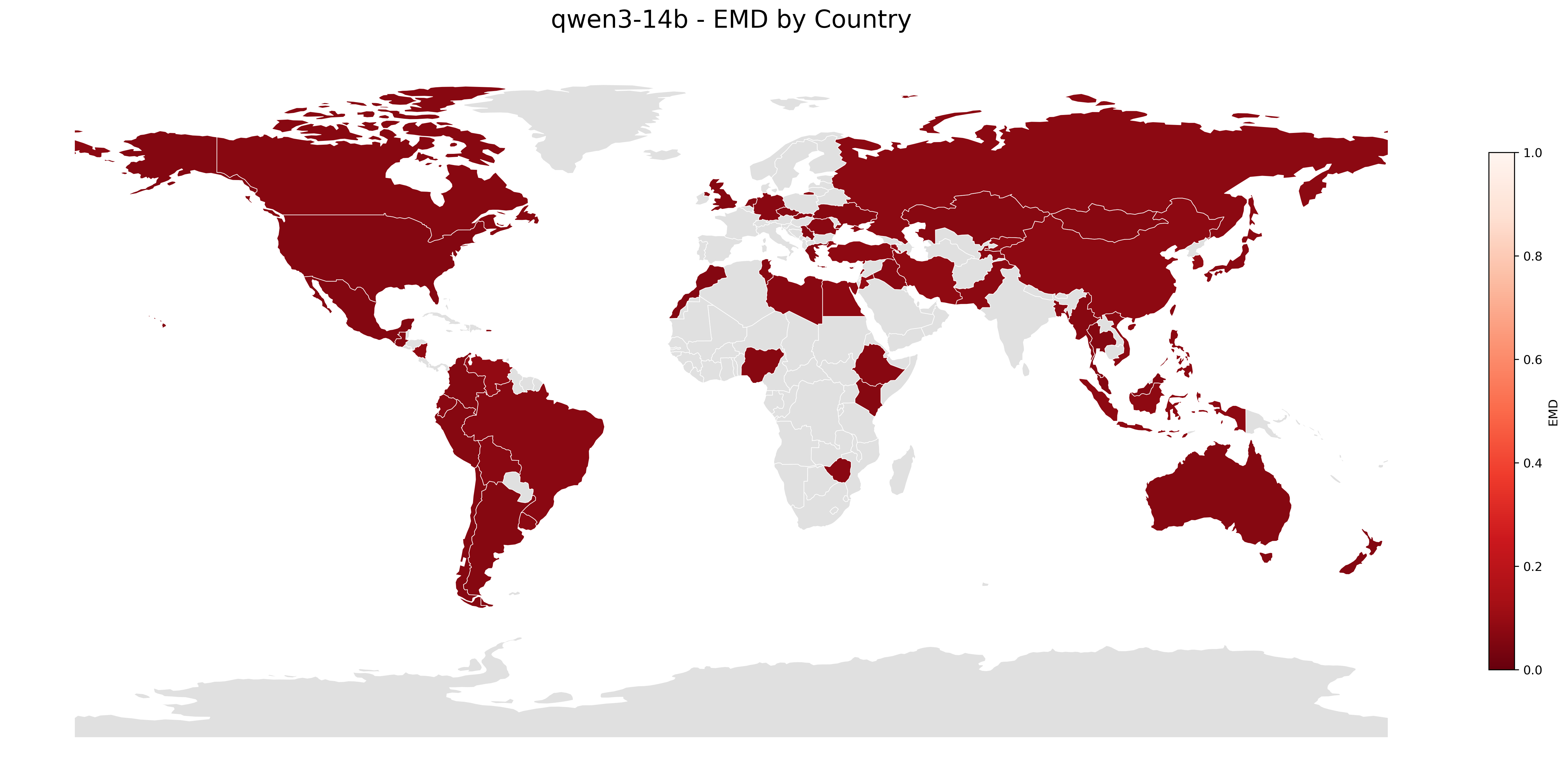}
    }
    \caption{Geographic distribution of CulturalSynth's WVS performance (Qwen3-14B): (a) 1-JSD gains, (b) EMD gains. Largest improvements (higher 1-JSD, lower EMD) cluster in non-WEIRD nations (Africa, Southeast Asia, Latin America), illustrating country-level equity gains; full multi-model maps in Appendix Figure~\ref{fig:country_maps}}
    \label{fig:country_map}
\end{figure}

\textbf{Equitable Culturally Grounded Rationales}: Figure \ref{fig:reason_q} compares the four reasoning quality scores with baselines. Baselines show limited reasoning quality: consistency scores$<$0.05, low informativeness, and poor semantic alignment, confirming that methods relying on internal knowledge alone \textbf{fail to produce coherent, culturally relevant rationales}. In contrast, CulturalSynth achieves the highest scores across all metrics, with particularly large gains in semantic alignment (2-30\%) and informativeness (+12\%), demonstrating that preference-guided, multi-perspective CoT synthesis produces rationale traces that are \textbf{logically coherent and semantically relevant} to diverse cultural contexts.

These results suggest that reasoning quality, along with prediction accuracy, \textbf{requires external cultural grounding}, motivating our examination of CulturalSynth's gains over stronger external-knowledge-enhanced baselines.

\subsection{Knowledge + Reasoning = Equitable}\label{sec:ablation}
We now use the baselines from the lower panel of Table \ref{tab:baselines} to examine the roles played by injecting external knowledge and reasoning selection on Qwen3-14B. Results from Table \ref{tab:baseline_res} reveal consistent limitations of baselines: wiki-only and WFB-only traces have factual anchors but suffer from distribution conflicts and low informativeness; dist-only traces achieve superficial alignment but lack factual grounding and produce generic rationales. CulturalSynth (WFB), using CIA World Factbook data, achieves comparable performance to CulturalSynth (Wikipedia), confirming \textbf{robustness across external knowledge sources}.

Overall, CulturalSynth consistently achieves the highest 1-JSD (0.74+) and lowest EMD (0.08-) across all splits, with superior reasoning quality, informativeness (0.011) is 5-30\% higher than knowledge-only variants, consistency (0.043) is 2\% higher than dist-only, and semantic alignment (0.1) shows the \textbf{strongest connection between reasoning and cultural context}.

These results highlight two key contributions to equitable opinion predictions: (1) structured external knowledge augmentation \textbf{addresses domain-specific reasoning opacity and Western-centric biases} that impact vanilla or self-deriving supervision (\S{\ref{sec:interal}} Self-Think and Zero-Shot), and (2) preference-filtered CoT reasoning further \textbf{calibrates distribution prediction, particularly for underrepresented and non-WEIRD populations} (the large gap between CulturalSynth and wiki/WFB/dist-only).

\begin{figure}[t]
    \centering
    \subfloat[1-JSD dispersion (lower = more equitable)]{
        \includegraphics[width=0.48\textwidth]{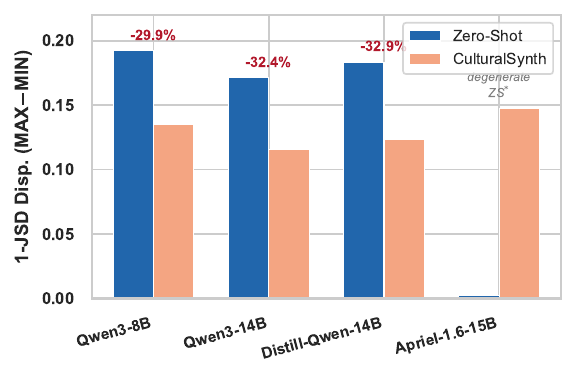}
    }
    \hfill
    \subfloat[EMD dispersion (lower = more equitable)]{
        \includegraphics[width=0.48\textwidth]{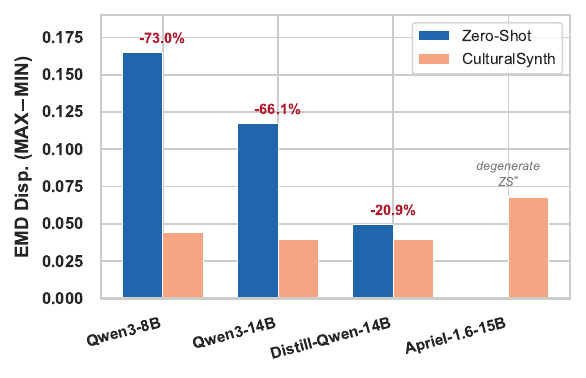}
    }
    \caption{Worst-case cross-cluster dispersion (MAX$-$MIN) on WVS across four models; lower = more equitable; CulturalSynth reduces dispersion by 30--33\% (1-JSD) / 21--73\% (EMD) vs.\ Zero-Shot for the three Qwen models; $^{*}$Apriel's ZS produces invalid distributions; near-zero dispersion reflects uniform failure}
    \label{fig:equity_gap}
\end{figure}

Other ablations (Table \ref{tab:ablation_res}) further confirm the value of combining knowledge + reasoning filtering. Critically, \textbf{no-think} matches CulturalSynth in-domain (1-JSD 0.7587 vs.\ 0.7590) but \textbf{collapses to 0.3012 on Pew} (below zero-shot 0.5101), confirming in-domain parity does not imply transferable signal beyond label memorization. The \textbf{Masked} variant removes distribution signals and still reaches 0.6436 (+0.134 over zero-shot), confirming a cultural/equity signal beyond numerical copying. These two controls establish that preference-guided rationales contribute measurable value beyond label supervision.

\subsection{Country-Level Gains}\label{sec:country}
Figure~\ref{fig:country_map} visualizes CulturalSynth's geographic gains on WVS (Qwen3-14B). Gains concentrate in non-WEIRD regions (Africa, Southeast Asia, Latin America), directly reflecting the equity contribution at country granularity. Across the top-5 countries, CulturalSynth achieves 1-JSD 0.85 and EMD 0.03 (70--80\% over 1st-token baselines); on the worst-5, where Zero-Shot and Self-Think collapse to near-random, CulturalSynth maintains a 40\% edge. Detailed top-5/worst-5 analysis in \S\ref{app:country_sensitivity}.

\subsection{Cross-Survey Transfer and Residual Contribution}\label{sec:pew}
The central methodological question is whether CulturalSynth's gains reflect transferable signal beyond label fitting and format compatibility. We address this by two controls.

\textbf{Transfer results.} We perform zero-shot transfer from CulturalSynth (trained on WVS) to two external surveys, \textbf{Pew} (GlobalOpinionQA) and Hofstede's VSM, using Qwen3-14B (Table~\ref{tab:pew_res}). On Pew (3-point categorical, format-mismatch), CulturalSynth preserves zero-shot-level performance (1-JSD only +0.007), as the culturally grounded rationales were learned for WVS's nuanced (4--10 point) scales and do not map onto Pew's structure. On VSM (5-point Likert, format-compatible), CulturalSynth reaches 1-JSD +0.092 over zero-shot, confirming transfer when the scale matches. We state format-compatible transfer (VSM) as the defensible claim and treat format mismatch (Pew) as an explicit limitation.
\begin{tableorg}[t]\centering
    \caption{Cross-survey zero-shot transfer (Qwen3-14B). \textbf{Pew} (GlobalOpinionQA; format-mismatch with WVS) shows minimal gains; \textbf{VSM} (format-compatible) shows meaningful gains. Scale-format compatibility drives transfer: compatible transfer is a defensible generalization claim, mismatch is an explicit limitation. Best values are \textbf{bold}; top-2 are highlighted light green.}
    \label{tab:pew_res}
    \resizebox{\linewidth}{!}{%
        \begin{tabular}{lcrrrrrr}
            \toprule
            \textbf{Survey}      & \textbf{Method} & \textbf{1-JSD $\uparrow$}            & \textbf{EMD $\downarrow$}  & \textbf{Consis.}                     & \textbf{LM Prob.}                     & \textbf{Inform.}                     & \textbf{SemAlign}                    \\ \midrule
            \multicolumn{8}{c}{\textbf{Pew} (3-pt categorical, format-mismatch)}                                                                                                                                                                                                    \\ \midrule
            \multirow{4}{*}{Pew} & ZS              & 0.5101                               & 0.3096                     & 0.0272                               & -0.0537                               & 0.0072                               & 0.0867                               \\
                                 & ST              & 0.5102                               & 0.3090                     & 0.0351                               & \textbf{-0.0522} & \textbf{0.0087} & \textbf{0.0898} \\
                                 & no-think        & 0.3012                               & 0.3265                     & --                                   & --                                    & --                                   & --                                   \\
                                 & CulturalSynth       & \textbf{0.5169} & 0.3004 & \textbf{0.0560} & -0.0536                               & 0.0071                               & 0.0890           \\ \midrule
            \multicolumn{8}{c}{\textbf{VSM} (5-pt Likert, format-compatible)}                                                                                                                                                                                                       \\ \midrule
            \multirow{2}{*}{VSM} & ZS              & 0.5098                               & 0.3112                     & --                                   & --                                    & --                                   & --                                   \\
                                 & CulturalSynth       & \textbf{0.6021}                      & \textbf{0.2087}            & --                                   & --                                    & --                                   & --                                   \\ \bottomrule
        \end{tabular}%
    }
\end{tableorg}

\textbf{Residual contribution.} We isolate the residual cultural/equity contribution through two controls: (i) \textbf{leakage control}, the Masked variant yields +0.134 1-JSD residual over zero-shot (Table~\ref{tab:ablation_res}); (ii) \textbf{format control}, VSM transfer yields +0.092 residual. Together with the 32\% cross-cluster dispersion reduction, these three residuals constitute the quantified cultural/equity contribution surviving format and leakage controls. The mechanism is that the Masked control removes the numerical channel at training time, so the surviving gain can only be carried by the distilled cultural content of the preference-filtered rationales themselves: a learned mapping from verifiable cultural context to distribution shape, rather than numerical copying.

\section{Conclusion}\label{sec:conclusion}
This paper advances the mission of \textbf{more equitable cross-cultural opinion prediction} framed as emergent distribution simulation in complex socio-cultural systems. We introduced CulturalSynth, a framework that combines structured external knowledge distillation with preference-guided rationale synthesis to address the dual gaps of missing verifiable cultural context and incoherent reasoning. By formalizing an eight-perspective cultural knowledge structure grounded in sociological theory and generating preference-filtered CoT rationales, CulturalSynth produces high-fidelity augmented training sequences that measurably reduce worst-case cross-cluster dispersion. CulturalSynth achieves over 30\% relative improvements in 1-JSD and EMD over strong baselines, with the largest gains for non-WEIRD regions (a 32\% cross-cluster dispersion reduction). Zero-shot transfer to Hofstede's VSM (compatible 5-point Likert) yields meaningful gains (+0.092 1-JSD), while transfer to Pew (3-point categorical) yields minimal gains owing to scale-format mismatch; after controlling for numerical leakage and format mismatch, a residual cultural/equity contribution (+0.09 to +0.13 in 1-JSD) persists. We release CulturalSynth-WVS as an open, simulatable data resource for reproducible cross-cultural social simulation. Future work may explore multi-scale training objectives to bridge survey formats, retrieval-augmented comparisons, and longitudinal cultural dynamics in support of equitable, decision-ready opinion simulation.

\section*{Limitations}

\paragraph{Reasoning-Label Alignment}
Stage 2 CoT generation is conditioned on ground-truth distributions, raising concerns about explanation leakage~\citep{jacovi2020towards,lipton2016mythos}. A regex scan confirms approximately 95\% of traces contain numerical values matching ground-truth percentages. The \textbf{Masked} variant (Table~\ref{tab:ablation_res}) controls for this leakage and still yields a +0.134 1-JSD residual over zero-shot, indicating a cultural signal beyond numerical copying. The released dataset documents that traces are post-hoc rationales generated under distribution conditioning.

\paragraph{Cross-Survey Format Mismatch}
Transfer is governed by scale-format compatibility: on Pew (3-point categorical) CulturalSynth gains only +0.007, while on VSM (5-point Likert) it gains +0.092 (Table~\ref{tab:pew_res}). Multi-scale objectives that bridge 3-point, 5-point, and nuanced scales are left to future work.

\paragraph{Knowledge Source and Reliability}
CulturalSynth relies primarily on Wikipedia, which may introduce editorial bias and uneven country coverage. Preference-guided filtering with SelfCheckGPT cannot identify systemic biases shared across generations. Ablations with the CIA World Factbook show comparable performance; human evaluation indicates strong factual quality (Fleiss' $\kappa$ = 0.78, $>$85\% rated 4--5). Future work should integrate more diverse knowledge sources (e.g., RAG, knowledge graphs).

\paragraph{Language, Cultural Coverage, and Generalizability}
Our study uses English-only prompts and treats countries as cultural proxies, limiting generalizability to other languages and overlooking intra-national diversity. We also restrict evaluation to models under 20B parameters and two surveys. These settings follow prior work~\citep{cao25specializing,alkhamissi24investigating} and yield strong results across 65 countries. Future work should extend to multilingual settings, larger models, longitudinal data, and finer-grained cultural variation.

\paragraph{Baseline Comparison Scope}
Our baselines focus on standard prompting and fine-tuning, omitting retrieval-augmented or citation-grounded methods that access external cultural evidence at inference time. Future work should compare against such methods to clarify whether label-conditioned rationale synthesis offers unique benefits beyond retrieval-augmented approaches.

\section*{Ethical Considerations}
The World Values Survey and the Pew Global Attitudes data (released via GlobalOpinionQA) are publicly available for research use, and Wikipedia content is used under its Creative Commons license. No personally identifiable information is collected, processed, or generated in this work.

This research is motivated by the goal of equitable cross-cultural opinion predictions as LLMs become increasingly global. Although CulturalSynth reduces worst-case cross-cluster dispersion (MAX$-$MIN of 1-JSD) by 32\%, fully equitable prediction remains unresolved. Knowledge sources may still encode Western-centric biases, and future work should develop explicit fairness metrics across cultural groups. Moreover, simulating social and cultural value distributions entails ethical risks, including stereotyping, misrepresentation of underrepresented cultures, and misuse in sensitive applications such as profiling or targeted persuasion.

We therefore encourage rigorous bias auditing, culturally informed interpretation, and caution in deployment affecting human populations. More broadly, this work aims to support a more interpretable opinion prediction of global cultural diversity and to promote responsible LLM-based social simulation in line with principles of fairness, accountability, and transparency.

\backmatter

\bmhead{Acknowledgements}
This work was supported by the National Natural Science Foundation of China under Grant No.~62576254, the National Key Research and Development Project of China under Grant No.~2024YFC3308400, and the Hubei Federation of Social Sciences under Grant No.~JCWHYB2025223.

\section*{Declarations}

\noindent\textbf{Competing interests.} The authors declare no competing interests.

\noindent\textbf{Data and code availability.} The CulturalSynth-WVS dataset and the analysis and figure-generation code are available at \url{https://github.com/alexc-l/CultSynth/}. The World Values Survey and the Pew Global Attitudes data (released via GlobalOpinionQA) are publicly available for research use under their respective licenses.

\noindent\textbf{Author contributions.} \textbf{Haijiang Liu}: Conceptualization, Methodology, Software, Validation, Investigation, Data curation, Writing---original draft, Writing---review \& editing, Visualization. \textbf{Chao Gao}: Writing---review \& editing, Visualization. \textbf{Muzhi Zhou}: Conceptualization, Methodology, Validation, Investigation, Writing---review \& editing. \textbf{Daniel Hershcovich}: Conceptualization, Methodology, Validation, Investigation, Writing---review \& editing. \textbf{Jinguang Gu}: Supervision, Writing---review \& editing.

\setcounter{mainfig}{\value{figure}}
\setcounter{maintab}{\value{table}}

\begin{appendices}
    \setcounter{figure}{\value{mainfig}}
    \setcounter{table}{\value{maintab}}
    \renewcommand{\thefigure}{\arabic{figure}}
    \renewcommand{\thetable}{\arabic{table}}

    \section{Prompt Designs}
\subsection{Prompts for Cultural Knowledge Generation}
\label{app:app1_prompt}
\begin{tableorg}[t]\centering
    \caption{Summarized prompt used for Stage 1 cultural knowledge generation. The model is instructed to produce objective, structured analysis from Wikipedia (or WFB), ensuring factual grounding and academic tone for cross-cultural value prediction.}
    \label{tbl:cultural_prompt}
    \resizebox{\TCW}{!}{%
        \begin{tabular}{ll}
            \specialrule{.2em}{.1em}{.1em}

            \textbf{Prompt for Cultural Knowledge Generation}                                                                                                                                                                                                                       \\ \hline
            \multicolumn{1}{l}{\textbf{Task:}}                                                                                                                                                                                                                                      \\
            \multicolumn{1}{l}{\begin{tabular}[c]{@{}l@{}}Act as a cultural anthropologist. Generate an objective, factual cultural analysis for country $c$ based on its Wikipedia page, covering 8 key perspectives for \\cross-cultural value prediction research.\end{tabular}} \\
            \multicolumn{1}{l}{\textbf{Perspectives to Analyze (2–3 substantial sentences each, ~150–200 words per factor):}}                                                                                                                                                       \\
            \multicolumn{1}{l}{1. Historical: development and cultural continuity, tradition vs. modernization, generational attitudes toward change.}                                                                                                                              \\
            \multicolumn{1}{l}{2. Political: system, governance, institutional structures, political trust, civic engagement.}                                                                                                                                                      \\
            \multicolumn{1}{l}{3. Economic: development, social and class dynamics, inequality attitudes, wealth distribution views.}                                                                                                                                               \\
            \multicolumn{1}{l}{4. Religious: landscape, spiritual practices, belief systems, demographics, societal role.}                                                                                                                                                          \\
            \multicolumn{1}{l}{5. Linguistic: diversity, official/regional languages, policies, impact on cohesion/identity.}                                                                                                                                                       \\
            \multicolumn{1}{l}{6. Social: organizations, family structures, cultural norms, hierarchy acceptance, elder respect.}                                                                                                                                                   \\
            \multicolumn{1}{l}{7. Educational: systems, innovation adoption, technology acceptance, digital literacy.}                                                                                                                                                              \\
            \multicolumn{1}{l}{8. Demographics: population characteristics, regional variations, generational composition.}                                                                                                                                                         \\
            \multicolumn{1}{l}{\textbf{Quality Requirements:}}                                                                                                                                                                                                                      \\
            \multicolumn{1}{l}{- Verifiable facts only; avoid stereotypes/overgeneralizations.}                                                                                                                                                                                     \\
            \multicolumn{1}{l}{- Include examples, statistics, regional variations when possible.}                                                                                                                                                                                  \\
            \multicolumn{1}{l}{- Objective, academic tone; equal detail per factor.}                                                                                                                                                                                                \\
            \multicolumn{1}{l}{- Acknowledge uncertainty where information is limited.}                                                                                                                                                                                             \\
            \bottomrule
        \end{tabular}%
    }
\end{tableorg}

We prompt the Cultural Analyzer LLM for structured cultural knowledge generation following Table \ref{tbl:cultural_prompt}.

\subsection{Prompt for Cultural Background Summarization}
\label{app:summ_prompt}
We prompt the Cultural Analyzer LLM to summarize the obtained cultural background for efficient reasoning generation:
\begin{boxH}
  \sffamily
  Help me summarize the following country background in 500 tokens. Focus on the aspects that contribute to revealing the diversity of human values. \texttt{[Previous analysis output]}.
\end{boxH}

\subsection{Prompts for Reasoning Synthesis}
\label{app:app2_prompt}
\begin{tableorg}[t]\centering
    \caption{Shortened prompt used for reasoning synthesis (Stage 2). The model is instructed to produce 3 diverse, grounded CoT explanations conditioned on the cultural background, ensuring factual diversity and logical coherence for subsequent filtering and SFT.}
    \label{tbl:reasoning_prompt}
    \resizebox{\TCW}{!}{%
        \begin{tabular}{ll}
            \specialrule{.2em}{.1em}{.1em}

            \textbf{Prompt for Reasoning Synthesis}                                                                                                                                                              \\ \hline
            \multicolumn{1}{l}{\textbf{Task:}}                                                                                                                                                                   \\
            \multicolumn{1}{l}{\begin{tabular}[c]{@{}l@{}}Generate 3 distinct, factual chain-of-thought (CoT) explanations for why people in country $c$ hold preference $[y_1: p_1,\dots,k_k:p_k]$ in the World \\
                    Values Survey question $q$, conditioned on the provided cultural background summary.\end{tabular}} \\
            \multicolumn{1}{l}{\textbf{Input:}}                                                                                                                                                                  \\
            \multicolumn{1}{l}{Country $c$, background summary $[background]$, question $q$, option preference $[y_1: p_1,\dots,k_k:p_k]$.}                                                                      \\
            \multicolumn{1}{l}{\textbf{Prompt (abridged for brevity; full version used in experiments):}}                                                                                                        \\
            \multicolumn{1}{l}{\begin{tabular}[c]{@{}l@{}}For the country of $c$, consider the following background summary: $[background]$                                                         \\
                    Now, for the World Values Survey question: '$q$', people in $c$ tend to prefer option $y_1$ over $y_2$.                                               \\
                    Using the provided background summary, generate 3 distinct thinking processes to explain why the option has preference of $[y_1: p_1,\dots,k_k:p_k]$. \\
                    Each thinking should:                                                                                                                                 \\
                    1. Identify the key cultural value or belief the question addresses, referencing the background.                                                      \\
                    2. Relate this value to the historical or cultural context of $c$, citing specific details from the background.                                       \\
                    3. Explain how this value and context lead to the given preference distribution.                                                                      \\
                    Ensure all thinking is factual, objective, and grounded in the provided background. Make the reasoning fluent and structured.                         \\
                    Do not directly copy numerical values from the preference distribution; provide reasoning based on cultural context.                                  \\
                    \\
                    \textbf{Output Format:} JSON object:                                                                                                                  \\
                    \{
                    "thinking\_processes": [\\
                                               \{"perspective": "perspective 1", "thinking\_process": "Complete thinking process 1"\},\\
                                               \{"perspective": "perspective 2", "thinking\_process": "Complete thinking process 2"\},\\
                                               \{"perspective": "perspective 5", "thinking\_process": "Complete thinking process 3"\} ]\}                                 \\
                    Generate the 3 thinking processes.\end{tabular}}              \\
            \multicolumn{1}{l}{\textbf{Output:}}                                                                                                                                                                 \\
            \multicolumn{1}{l}{JSON with 3 distinct perspectives and corresponding reasoning processes.}                                                                                                         \\ \hline
        \end{tabular}%
    }
\end{tableorg}

We prompt Reasoning Generator LLM for large-scale reasoning chains generation by Table \ref{tbl:reasoning_prompt}.

\section{CulturalSynth-WVS Distribution}
\begin{tableorg}[t]\centering
    \caption{\textbf{Country and question splits} that we use in our experiments with WVS data. Splits seen during training are highlighted in \textbf{bold}.}
    \label{tb:dataset_split}
    \begin{minipage}[t]{0.48\linewidth}
        \centering
        \resizebox{\dimexpr 0.5\TCW\relax}{!}{
            \begin{tabular}{lll}
                \toprule
                \textbf{Countries} & \textbf{Description}                    & \textbf{N} \\
                \midrule
                \bm{$C_1$}         & All WVS countries not in $C_2$ or $C_3$ & 46         \\
                $C_2$              & African countries                       & 8          \\
                $C_3$              & Medium-GDP countries                    & 11         \\
                \bottomrule
            \end{tabular}
        }
    \end{minipage}
    \begin{minipage}[t]{0.48\linewidth}
        \centering
        \resizebox{\dimexpr 0.5\TCW\relax}{!}{
            \begin{tabular}{lll}
                \toprule
                \textbf{Questions} & \textbf{Description}                     & \textbf{N} \\
                \midrule
                \bm{$Q_1$}         & All WVS questions not in $Q_2$ or $Q_3$  & 150        \\
                $Q_2$              & Q's about religious and ethical values   & 35         \\
                $Q_3$              & Q's about political interest and culture & 59         \\
                \bottomrule
            \end{tabular}
        }
    \end{minipage}
\end{tableorg}

\begin{tableorg}[t]\centering
    \caption{\textbf{WVS dataset statistics} across the country ($C$) and question ($Q$) splits we use in our experiments.
        Splits seen during training are highlighted in \textbf{bold}. The number of entries is not necessarily $C$ $\times$ $Q$ because some entries are missing from survey results.}
    \label{tb:dataset_statistics}
    \resizebox{\dimexpr 0.6\TCW\relax}{!}{
        \begin{tabular}{lccccccc}
            \toprule
            \textbf{Split}     & \textbf{Train} & \textbf{Valid} & \multicolumn{5}{c}{\textbf{Test}}                                           \\  \midrule \midrule
            \textbf{Countries} & \bm{$C_1$}     & \bm{$C_1$}     & \bm{$C_1$}                        & $C_2$      & $C_2$ & $C_3$      & $C_3$ \\
            \textbf{Questions} & \bm{$Q_1$}     & $Q_2$          & $Q_3$                             & \bm{$Q_1$} & $Q_3$ & \bm{$Q_1$} & $Q_3$ \\  \midrule
            \textbf{Entries}   & 6,841          & 1,586          & 2,719                             & 1,179      & 471   & 1,644      & 660   \\
            \bottomrule
        \end{tabular}}
\end{tableorg}

The split and statistical information of the dataset are presented in Table~\ref{tb:dataset_split} and Table~\ref{tb:dataset_statistics}, respectively.

\section{Detailed Reasoning Quality Metrics}
\label{app:metrics}
We evaluate the synthesized chain-of-thought (CoT) traces using four metrics adapted from ReCEval~\citep{prasad23receval}. Our implementation uses vLLM for efficient batch inference and standardizes certain computations. Missing reasoning traces (no reasoning output) are assigned the theoretical lower bound of 0.0 on all metrics. Below, we detail only the two metrics with notable implementation differences from the original ReCEval; the remaining two (Consistency and LM Probability) follow the standard formulation.

\paragraph{Informativeness (Inform.)}
Measuring the average step-wise probability gain toward the correct answer.

We manually split the reasoning trace $r$ into four evenly standardized steps (via sentence splitting with padding/trimming for consistency) for simplicity. For each step $k$:
\begin{equation}
  \begin{aligned}
    \text{gain}_k ={} & P(\text{option} \mid r_{1:k}, q, c)     \\
                      & - P(\text{option} \mid r_{1:k-1}, q, c)
  \end{aligned}
\end{equation}
The final score of the response is the average over the 4 steps.

\paragraph{Semantic Alignment (SemAlign.)}
Measuring topical/semantic relevance of the reasoning to the input.

We calculate the cosine similarity between XLM-RoBERTa embeddings of the reasoning $r$ and the concatenated input triplet $  (q, c, b_c)  $:
\begin{equation}
  \cos(\mathbf{e}_r, \mathbf{e}_{(q,c,b_c)}) = \frac{\mathbf{e}_r \cdot \mathbf{e}_{(q,c,b_c)}}{\|\mathbf{e}_r\| \|\mathbf{e}_{(q,c,b_c)}\|}
\end{equation}

These adaptations ensure scalable, consistent evaluation of reasoning quality for cross-cultural survey simulation.

\section{Implementation Details}
\label{app:baseline}

Table~\ref{tab:baselines} summarizes the baseline configurations; below, we detail the training setups for Refined 1st and Self-Think.

\begin{tableorg}[t]\centering
    \caption{Baseline configurations showing included/excluded components.}
    \label{tab:baselines}
    \resizebox{\TCW}{!}{%
        \begin{tabular}{lcccll}
            \toprule
            \textbf{Baseline}            & \textbf{External Knowledge} & \textbf{Reasoning Synthesis} & \textbf{Preference Filtering} & \textbf{Knowledge Source} & \textbf{Description}                                                 \\
            \midrule
            \textbf{Zero-Shot}           & \ding{55}                   & \ding{55}                    & \ding{55}                     & None                      & Vanilla LLM inference on raw $(c, q)$ prompts                        \\
            \textbf{Refined 1st} & \ding{55}                   & \ding{51}                    & \ding{55}                     & Internal                  & Self-driven CoT with first-token alignment \citep{cao25specializing} \\
            \textbf{Self-Think (ST)}     & \ding{55}                   & \ding{51}                    & \ding{55}                     & Internal                  & Self-supervised CoT updated during training                          \\
            \midrule
            \textbf{wiki-only}           & \ding{51}                   & \ding{51}                    & \ding{55}                     & Wikipedia                 & Reasoning grounded only in Wikipedia cultural knowledge              \\
            \textbf{WFB-only}            & \ding{51}                   & \ding{51}                    & \ding{55}                     & World Factbook            & Reasoning grounded only in CIA World Factbook data                   \\
            \textbf{dist-only}           & \ding{55}                   & \ding{51}                    & \ding{55}                     & Internal                  & Reasoning generated from distribution signals only                   \\
            \textbf{CulturalSynth (WFB)}     & \ding{51}                   & \ding{51}                    & \ding{51}                     & World Factbook            & Full pipeline with World Factbook knowledge source                   \\
            \textbf{CulturalSynth (Wiki)}    & \ding{51}                   & \ding{51}                    & \ding{51}                     & Wikipedia                 & Full pipeline with Wikipedia knowledge source (our method)           \\
            \bottomrule
        \end{tabular}
    }
\end{tableorg}

\paragraph{1st-Token Alignment (Refined 1st)}
This baseline follows the supervised first-token method of \citet{cao25specializing}, with our refinement to incorporate self-driven chain-of-thought (CoT) reasoning while maintaining supervision exclusively on the first token of the final prediction (after the thinking step). We formulate a data example as:
\begin{boxH}
  \sffamily
  Question: \texttt{$[q]$}, Country: \texttt{$[c]$}, Background: \texttt{$[b_c]$}

  <think>
    [Self-generated CoT reasoning, leave blank and masked for self-driven training]
  </think>

    [First generated token]
\end{boxH}

\paragraph{Self-Think}
This self-supervised variant tests whether the model can automatically update its internal reasoning process during fine-tuning solely based on answer supervision, without explicit CoT labels or external synthesis.

\begin{boxH}
  \sffamily
  Question: \texttt{$[q]$}, Country: \texttt{$[c]$}, Background: \texttt{$[b_c]$}

  <think>
    [Self-generated CoT reasoning, leave blank and masked for self-driven training]
  </think>

    [JSON distribution]
\end{boxH}

\section{Full Country Results}
\label{app:country_results}
\begin{figure}[ht]
    \centering
    \subfloat[Qwen3-14B EMD]{
        \includegraphics[width=0.45\textwidth]{figures/country_maps/qwen3-14b_emd_world_map.png}
    }\hfill
    \subfloat[Qwen3-14B JSD]{
        \includegraphics[width=0.45\textwidth]{figures/country_maps/qwen3-14b_jsd_world_map.png}
    }
    \\
    \subfloat[Qwen3-8B EMD]{
        \includegraphics[width=0.45\textwidth]{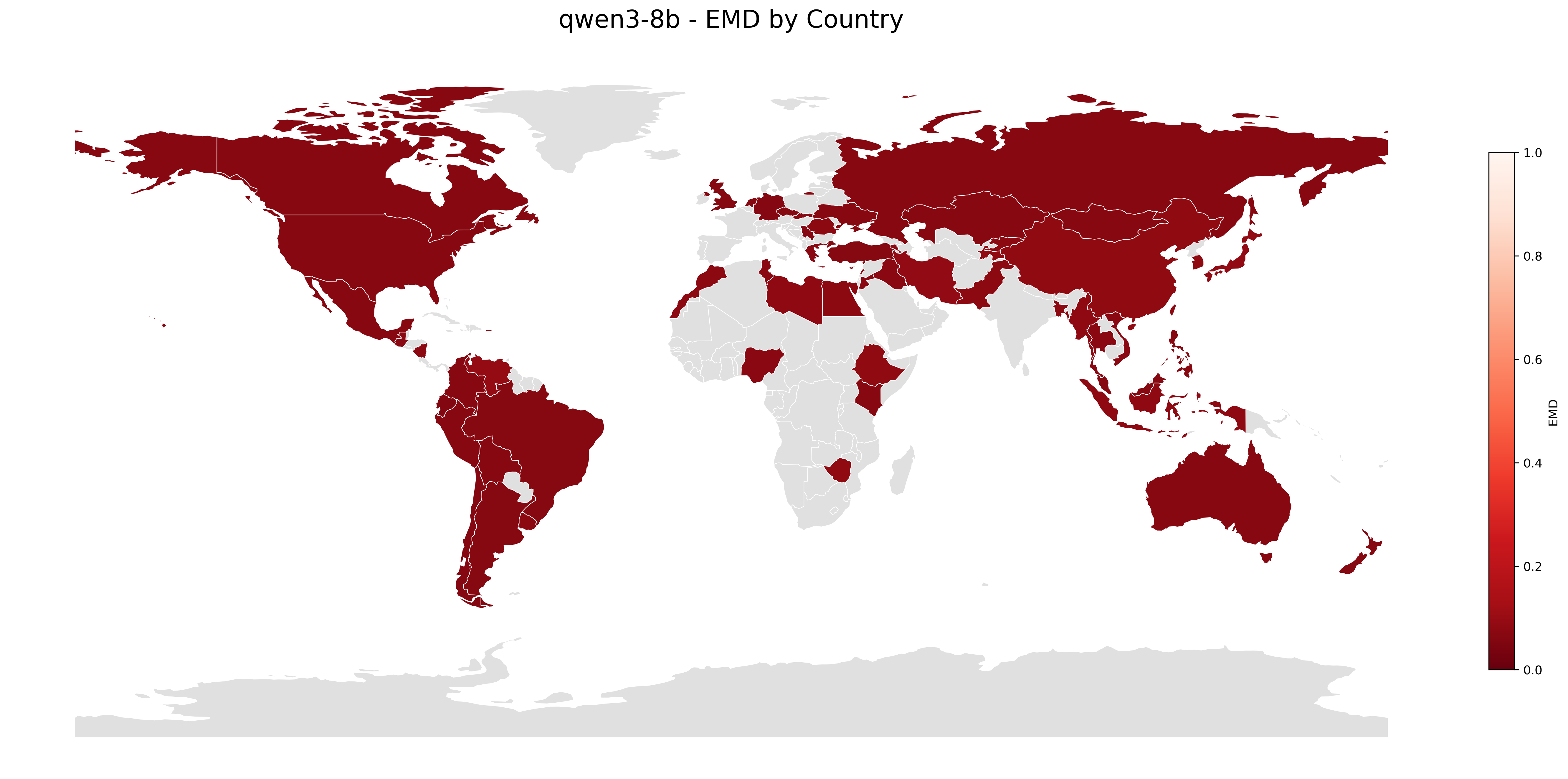}
    }\hfill
    \subfloat[Qwen3-8B JSD]{
        \includegraphics[width=0.45\textwidth]{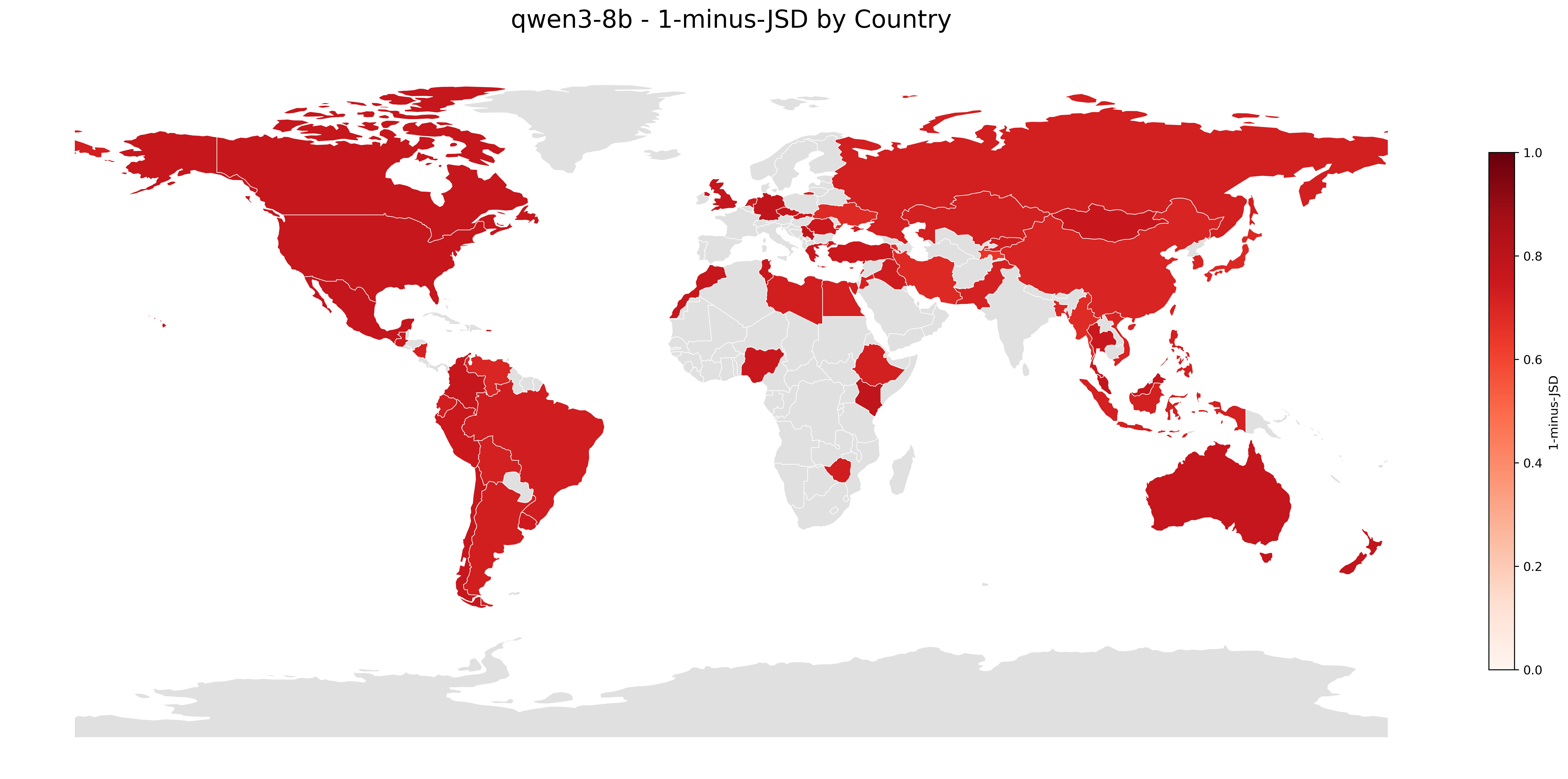}
    }
    \caption{World map visualizations for Qwen3 models on EMD and JSD metrics}
    \label{fig:country_maps}
\end{figure}

\begin{figure}[ht]
    \centering
    \subfloat[Aprriel-1.5-15B EMD]{
        \includegraphics[width=0.45\textwidth]{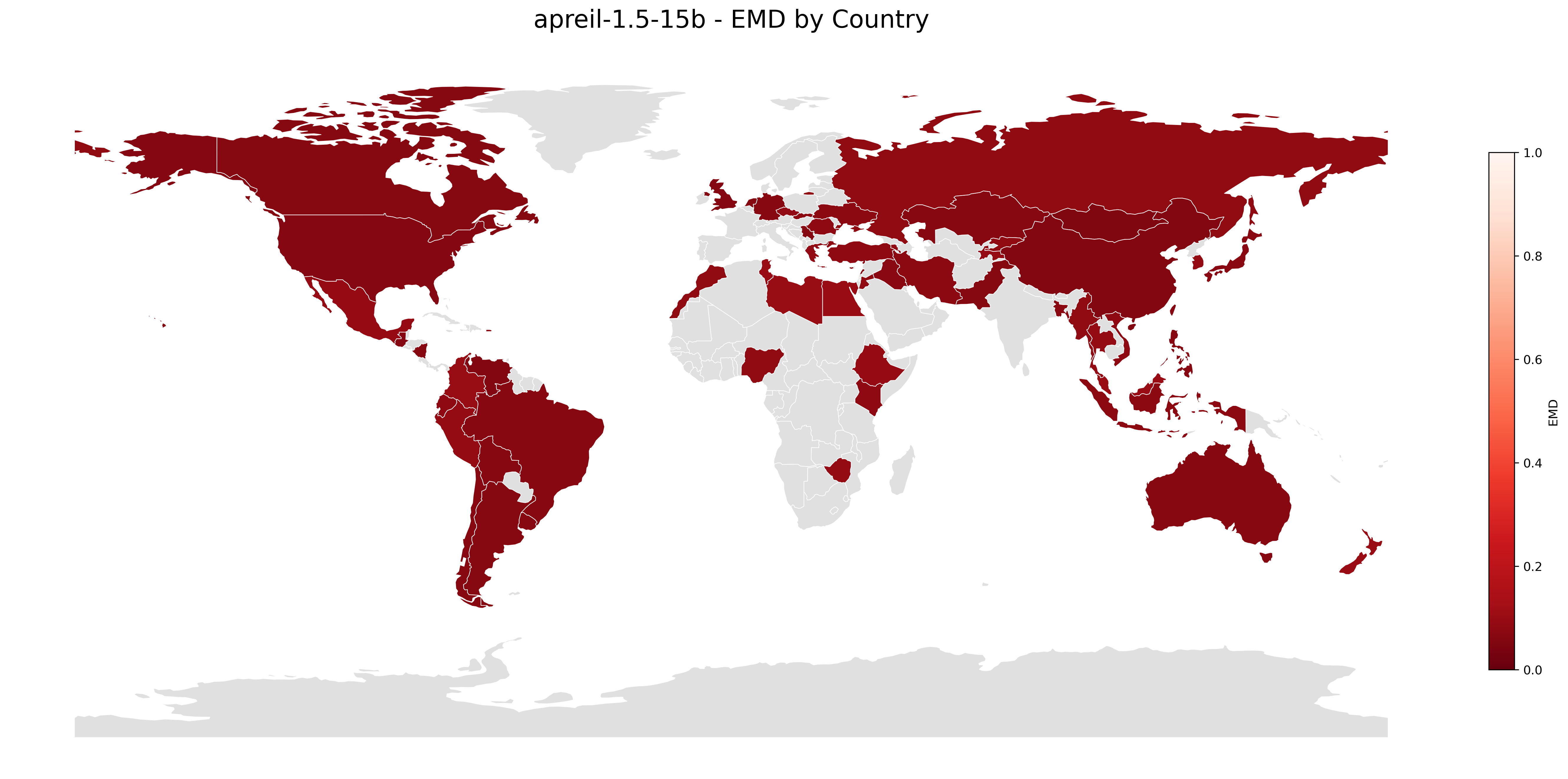}
    }\hfill
    \subfloat[Aprriel-1.5-15B JSD]{
        \includegraphics[width=0.45\textwidth]{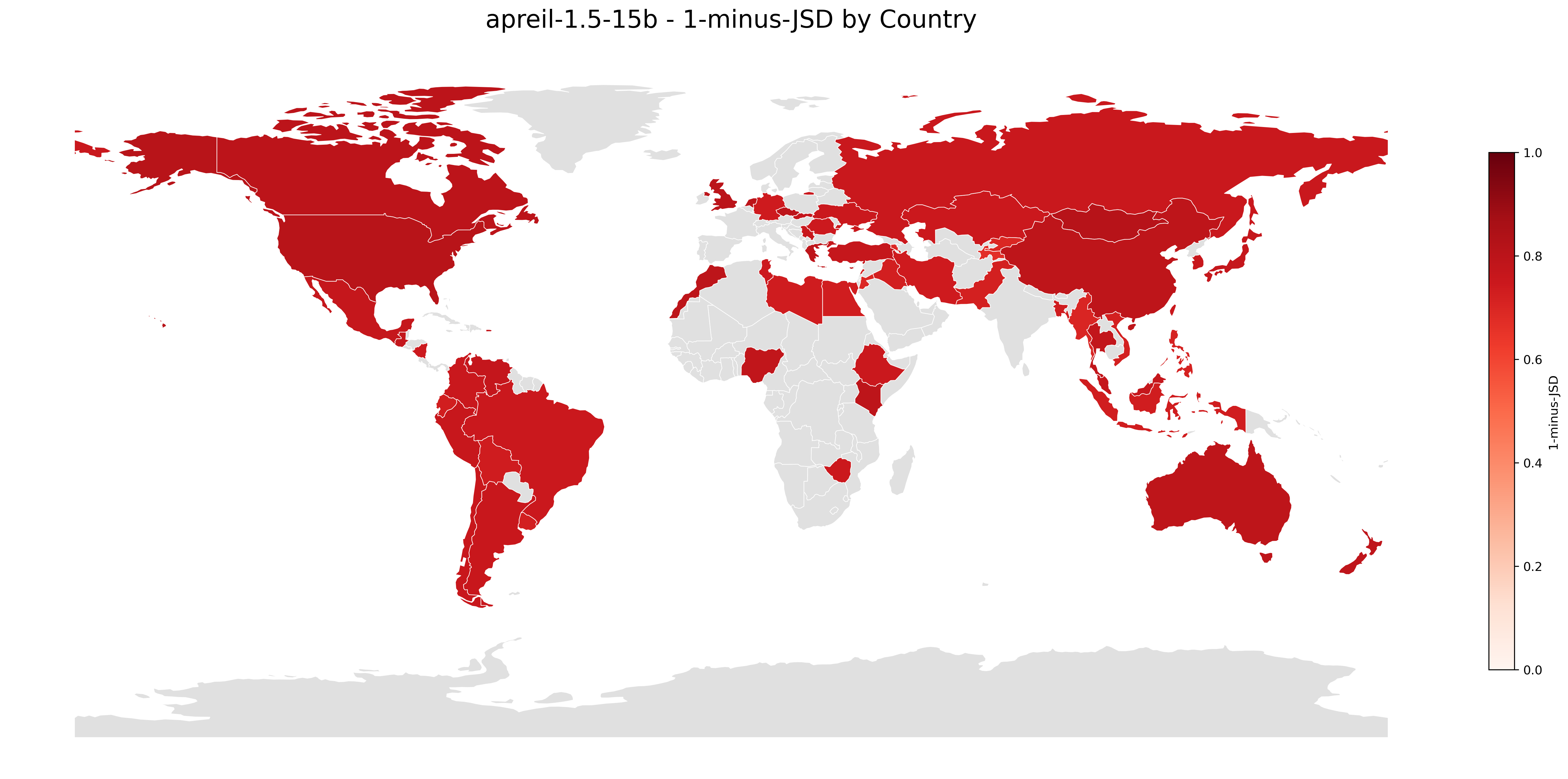}
    }
    \\
    \subfloat[Distill-Qwen-14B EMD]{
        \includegraphics[width=0.45\textwidth]{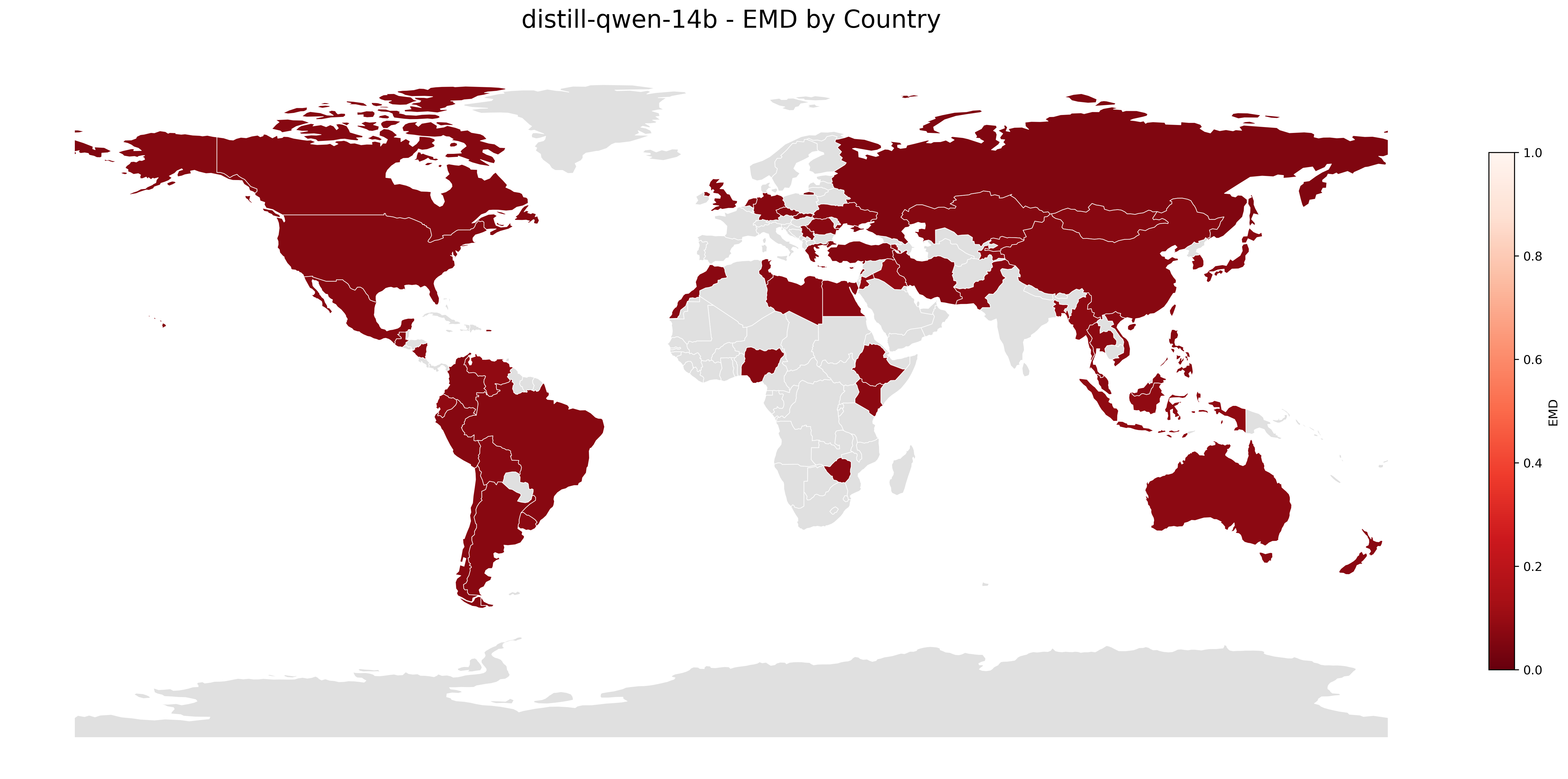}
    }\hfill
    \subfloat[Distill-Qwen-14B JSD]{
        \includegraphics[width=0.45\textwidth]{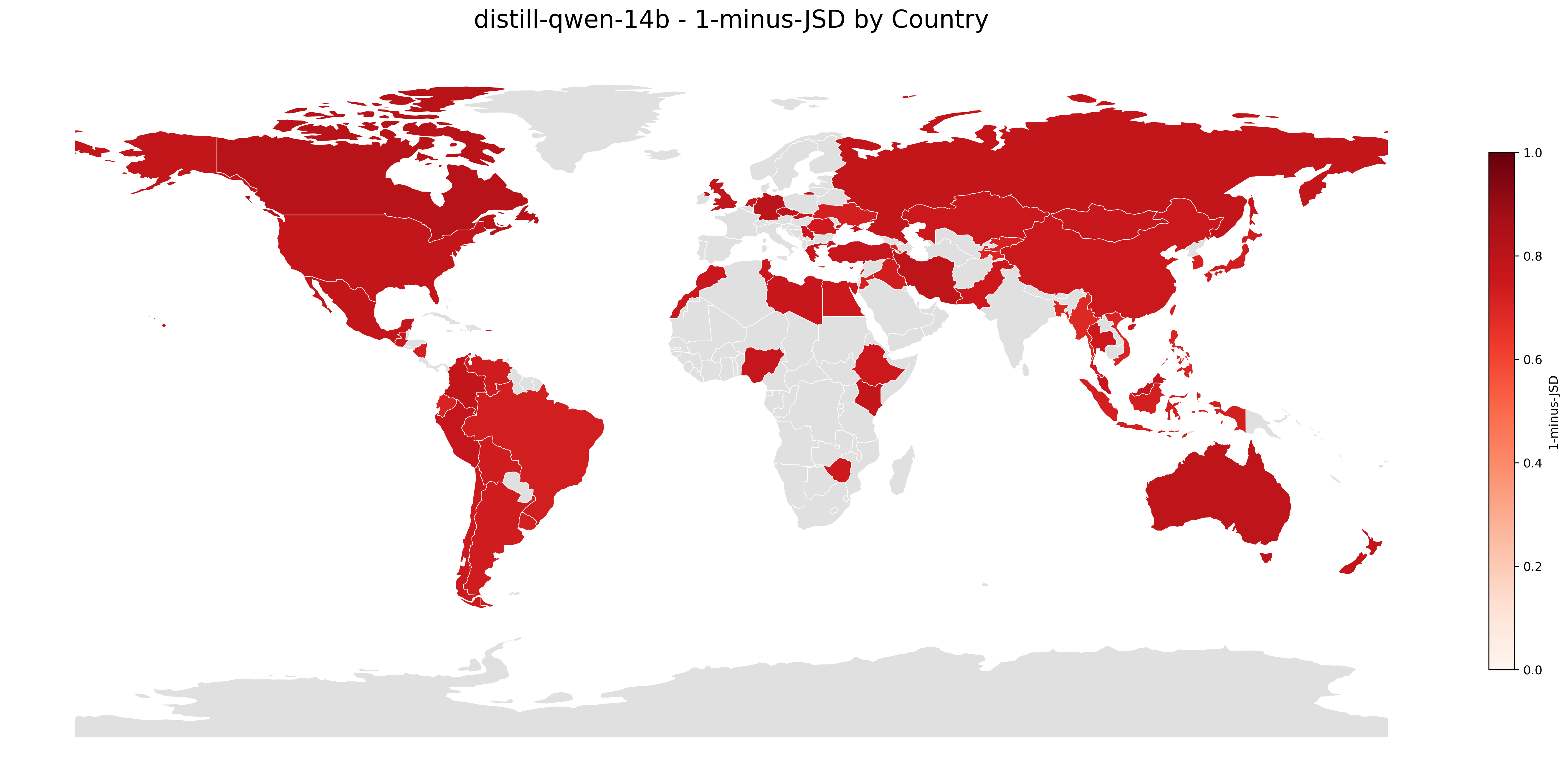}
    }
    \caption{World map visualizations for Aprriel-1.5-15B and Distill-Qwen-14B models on EMD and JSD metrics}
    \label{fig:country_maps_distill}
\end{figure}

To provide comprehensive transparency on model performance across diverse cultural contexts, we present full country-level results for all evaluated models on both 1-JSD and EMD metrics. Figures \ref{fig:country_maps} through \ref{fig:country_maps_distill} visualize performance distributions across the world, enabling qualitative assessment of geographic and cultural patterns.

The world map visualizations reveal several key patterns that align with our mission of equitable cross-cultural opinion understanding:

\textbf{Uniform improvement across geographic regions}: CulturalSynth consistently improves over baselines across all continents, with particularly visible gains in regions historically underrepresented in NLP research (Sub-Saharan Africa, South Asia, Southeast Asia).

\textbf{Performance gradient from WEIRD to non-WEIRD}: Western countries (North America, Western Europe) show the lowest error (darker blue), while performance progressively degrades in regions with less Wikipedia coverage. This gradient is expected and validates the knowledge source limitation acknowledged in our paper.

\textbf{Darkness reduction indicates equity gains}: The maps show that CulturalSynth reduces the darkness (error) more substantially in non-WEIRD regions compared to WEIRD regions, demonstrating the equity impact of our approach.

\textbf{Model consistency}: The geographic patterns are consistent across model sizes (8B vs 14B) and architectures, indicating robustness of the CulturalSynth framework.

These visualizations provide qualitative validation that grounding predictions in verifiable external cultural knowledge narrows the performance gap between WEIRD and non-WEIRD regions, advancing the mission of equitable AI systems that serve diverse populations worldwide.

\subsection{Country Sensitivity Analysis}
\label{app:country_sensitivity}
\begin{figure}[h]
  \centering
  \includegraphics[width=0.95\textwidth]{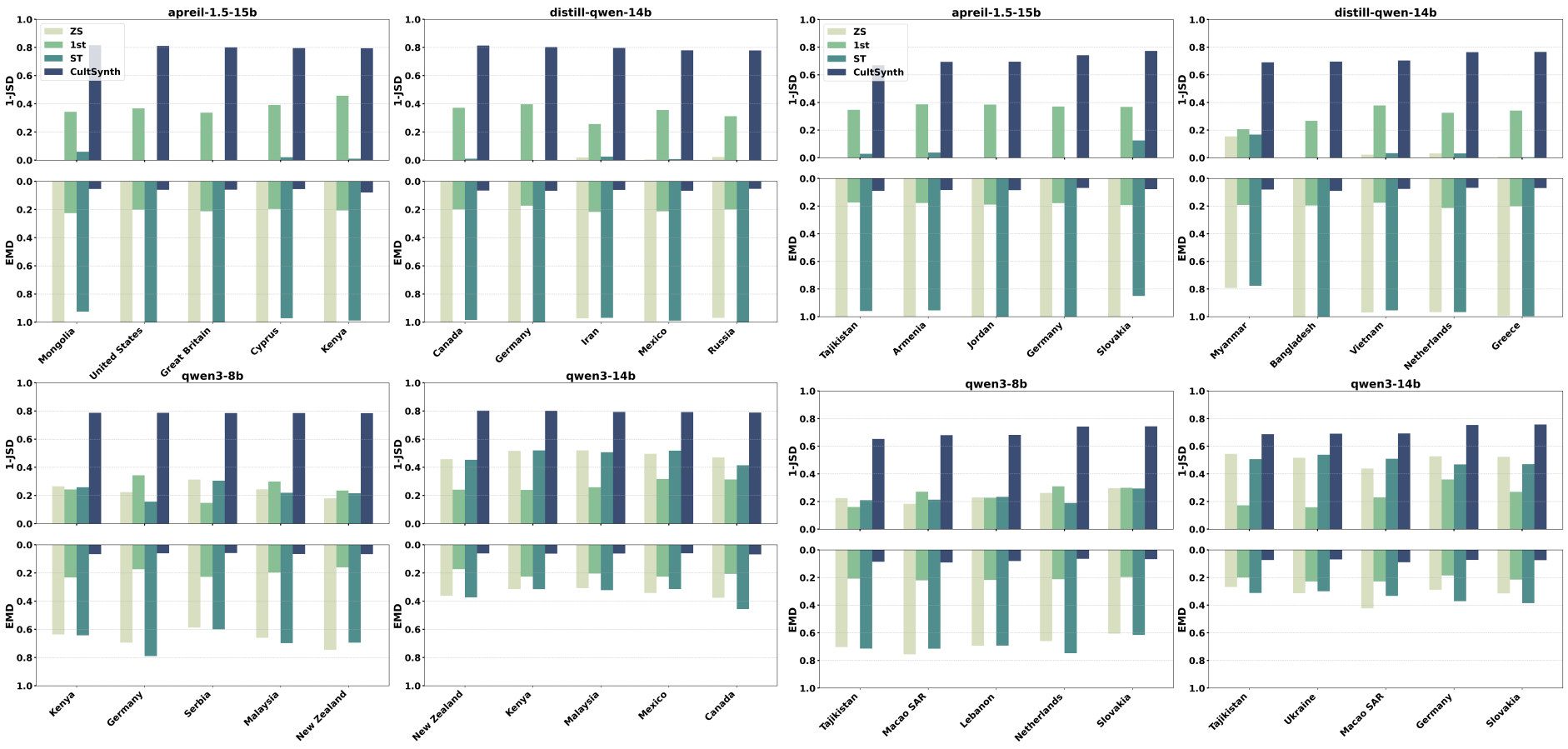}
  \caption{Performance by country (Qwen3-14B). \textbf{Left:} top-5 countries; \textbf{Right:} worst-5 countries (Tajikistan, Myanmar, Vietnam, etc.). CulturalSynth achieves strong margins over baselines in both regimes, with the largest relative gains on the worst performers, where Zero-Shot and Self-Think collapse to near-random performance.}
  \label{fig:country_sensitivity}
\end{figure}

To examine whether performance gains are driven by specific regions or countries, we analyze the top-5 and worst-5 performing countries measured by 1-JSD and EMD (Figure \ref{fig:country_sensitivity}).

Across the top-5 countries by both metrics, CulturalSynth achieves the highest 1-JSD (0.85) and the lowest EMD (0.03), outperforming 1st-token baselines by 70\% and 80\%, respectively. In challenging cases, where Zero-Shot and Self-Think collapse to near-random performance, CulturalSynth maintains a 40\% edge through its multi-perspective cultural grounding, even when individual perspectives have limited coverage. \textbf{Country-level gains are consistent} across all evaluated models, with top performers (Canada, USA, UK) exhibiting well-documented cultural characteristics and worst performers (Tajikistan, Myanmar, Vietnam) showing greater cultural divergence from WEIRD norms.

\section{Full Topic-Stratified Results}
\label{app:full_res}
\definecolor{l_red}{HTML}{e66f51}
\definecolor{l_yellow}{HTML}{eac46a}
\definecolor{l_green}{HTML}{299f8b}
\definecolor{l_blue}{HTML}{264653}
\begin{tableorg}[t]\centering
    \caption{Full Topic-Stratified Performance on WVS Data. CulturalSynth consistently achieves the highest 1-JSD and lowest EMD in every topic, with particularly pronounced relative gains on reasoning-intensive topics (e.g., Migration, Postmaterialist Index, Corruption) where structured CoT reasoning provides the most benefit, validating the effectiveness of preference-guided, multi-perspective augmentation in culturally sensitive domains.}
    \label{tab:full_res}
    \resizebox{\TCW}{!}{%
\begin{tabular}{llrrrrrrrrrrrrrrrrr}
            \toprule
            \multirow{2}{*}{\textbf{Metric}}                                         &
            \textbf{Model}                                                           &
            \multicolumn{4}{c}{\textbf{Qwen3-8B}}           &
            \multicolumn{4}{c}{\textbf{Qwen3-14B}}       &
            \multicolumn{4}{c}{\textbf{Distill-Qwen-14B}} &
            \multicolumn{4}{c}{\textbf{Apriel-1.6-15B}}      \\
                                                                                     &
            \textbf{Method}                                                          &
            \multicolumn{1}{c}{\textbf{ZS}}                 &
            \multicolumn{1}{c}{\textbf{1st}}                &
            \multicolumn{1}{c}{\textbf{ST}}                 &
            \multicolumn{1}{c}{\textbf{CulturalSynth}}          &
            \multicolumn{1}{c}{\textbf{ZS}}              &
            \multicolumn{1}{c}{\textbf{1st}}             &
            \multicolumn{1}{c}{\textbf{ST}}              &
            \multicolumn{1}{c}{\textbf{CulturalSynth}}       &
            \multicolumn{1}{c}{\textbf{ZS}}               &
            \multicolumn{1}{c}{\textbf{1st}}              &
            \multicolumn{1}{c}{\textbf{ST}}               &
            \multicolumn{1}{c}{\textbf{CulturalSynth}}        &
            \multicolumn{1}{c}{\textbf{ZS}}                &
            \multicolumn{1}{c}{\textbf{1st}}               &
            \multicolumn{1}{c}{\textbf{ST}}                &
            \multicolumn{1}{c}{\textbf{CulturalSynth}}
            \\
\bottomrule
        \end{tabular}%
    }
\end{tableorg}

\begin{figure}[h]
  \centering
  \includegraphics[width=0.8\linewidth]{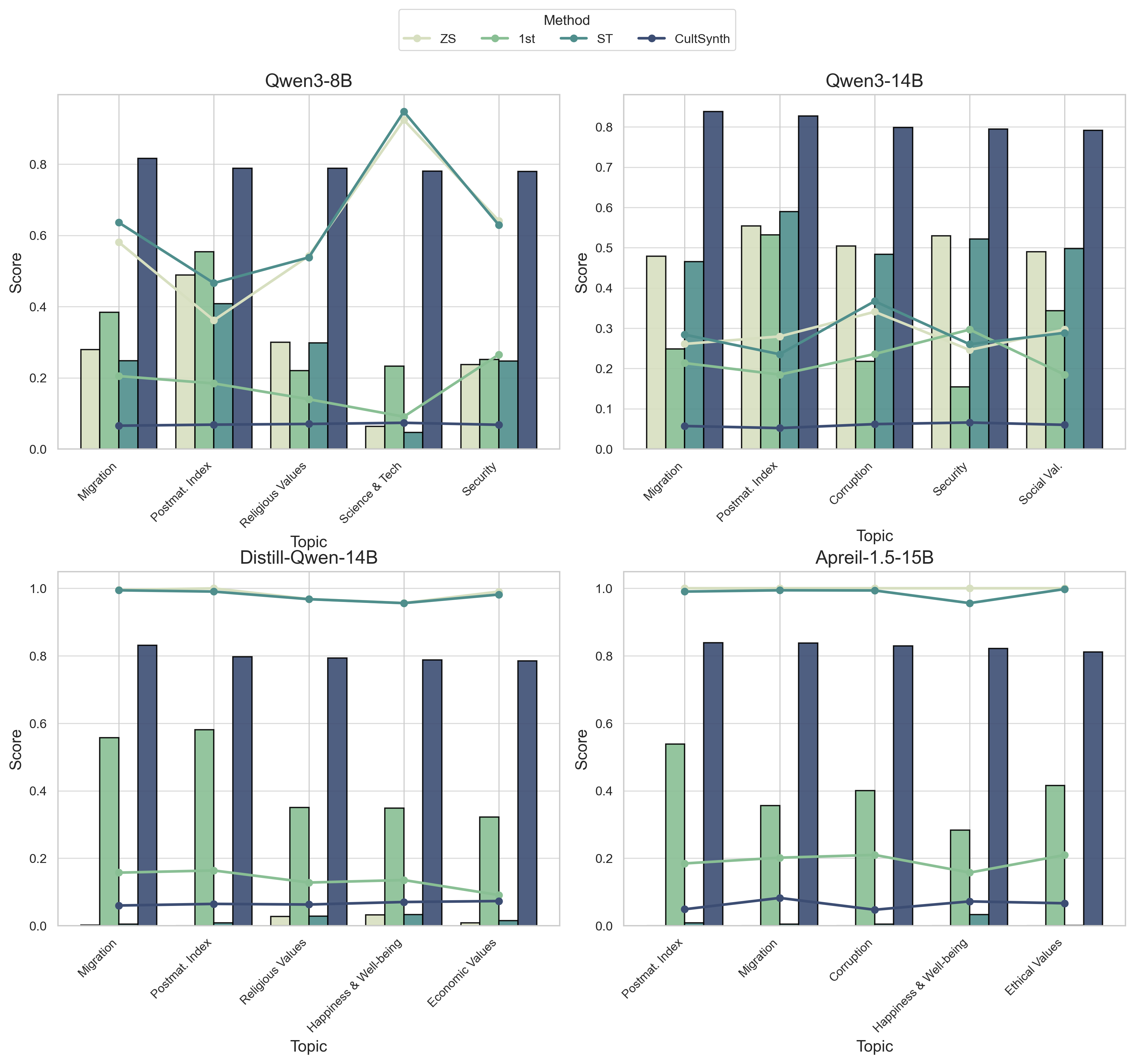}
  \caption{Performance by Top-5 CulturalSynth-Performing Topics. CulturalSynth achieves the highest 1-JSD (bar) and EMD (line), with stronger gains in reasoning-heavy ones such as Migration and Postmaterialist Index.}
  \label{fig:topic}
\end{figure}

We provide the complete topic-stratified results across all evaluated topics, reporting 1-JSD and EMD for each method and model on WVS data. Full results in Table\ref{tab:full_res} and Figure~\ref{fig:topic} show CulturalSynth consistently outperforms baselines in every topic, with the largest relative gains on reasoning-intensive topics (Migration, +30\% 1-JSD; Science \& Technology, +80\% 1-JSD) and steady improvements on less controversial topics (Postmaterialist Index, +20\% 1-JSD). By grounding CoT in verifiable cultural facts and enforcing logical coherence, CulturalSynth enables \textbf{precise attribution of observed preferences} to specific societal factors, addressing a key limitation of baselines that rely on generic internal knowledge or minimal supervision.

\subsection{Topic Abbreviation Mapping}
For improved visual clarity in the main figures and tables, we use the abbreviations for topic names defined in Table \ref{tab:topic_abv}.
\begin{tableorg}[t]\centering
    \caption{Topic Abbreviation Mapping}
    \label{tab:topic_abv}
    \resizebox{\dimexpr 0.7\TCW\relax}{!}{
        \begin{tabular}{ll}
            \toprule
            \textbf{Full Topic Name}                           & \textbf{Abbreviation}   \\ \midrule
            POLITICAL INTEREST \& POLITICAL PARTICIPATION      & Pol. Interest \& Part.  \\
            POLITICAL CULTURE \& POLITICAL REGIMES             & Pol. Culture \& Regimes \\
            SOCIAL VALUES, ATTITUDES \& STEREOTYPES            & Social Val.             \\
            HAPPINESS AND WELL-BEING                           & Happiness \& Well-being \\
            SOCIAL CAPITAL, TRUST \& ORGANIZATIONAL MEMBERSHIP & Social Capital \& Trust \\
            ECONOMIC VALUES                                    & Economic Values         \\
            CORRUPTION                                         & Corruption              \\
            MIGRATION                                          & Migration               \\
            SECURITY                                           & Security                \\
            POSTMATERIALIST INDEX                              & Postmat. Index          \\
            SCIENCE \& TECHNOLOGY                              & Science \& Tech         \\
            RELIGIOUS VALUES                                   & Religious Values        \\
            ETHICAL VALUES AND NORMS                           & Ethical Values          \\ \bottomrule
        \end{tabular}%
    }
\end{tableorg}

\section{Human Verification Results}
\label{app:human_eval}
To validate the quality of CulturalSynth-generated CoT traces, we conducted a human evaluation with three expert annotators rating 100 randomly selected traces across diverse countries and topics. Annotators evaluated each trace on three dimensions using a 5-point scale (1 = poor, 5 = excellent): (1) factual accuracy, (2) cultural relevance, and (3) logical coherence.

\paragraph{Annotation Prompt}
Annotators received the following instructions as Figure \ref{fig:annotation_prompt}.

\begin{figure}[ht]
    \centering
    \resizebox{\dimexpr 0.8\TCW\relax}{!}{
        \begin{tcolorbox}[colback=grey, colframe=d_grey, leftrule=6pt, boxrule=0pt, width=0.9\textwidth]
            \sffamily
            \textbf{Human Evaluation Annotation Prompt} \\

            Please evaluate the quality of this chain-of-thought reasoning trace for predicting survey responses in the target country. Rate each dimension from 1 (poor) to 5 (excellent):

            \textbf{1. Factual Accuracy}: To what extent is the reasoning grounded in verifiable facts about the country?

            \textbf{2. Cultural Relevance}: How appropriate is the cultural context for understanding the target country?

            \textbf{3. Logical Coherence}: How well does the reasoning connect cultural context to the predicted preferences?

            \textbf{Input}: \\
            Country: [Country Name] \\
            Question: [WVS Question] \\
            CoT Reasoning: [Generated Reasoning] \\
            Target Distribution: [Observed WVS Distribution]

            \textbf{Output}: \\
            Factual Accuracy: [1-5] \\
            Cultural Relevance: [1-5] \\
            Logical Coherence: [1-5] \\
            Comments (optional): [Any notes]
        \end{tcolorbox}
    }
    \caption{Annotation prompt used for human verification of CoT reasoning traces. Annotators rated each trace on three dimensions: factual accuracy, cultural relevance, and logical coherence.}
    \label{fig:annotation_prompt}
\end{figure}

\begin{tableorg}[t]\centering
    \caption{Human verification results for 100 CoT traces. Inter-annotator agreement measured via Fleiss' $\kappa$.}
    \label{tab:human_eval}
    \resizebox{\dimexpr 0.9\TCW\relax}{!}{%
        \begin{tabular}{lcccc}
            \toprule
            \textbf{Metric}  & \textbf{Overall} & \textbf{Factual Accuracy} & \textbf{Cultural Relevance} & \textbf{Logical Coherence} \\
            \midrule
            Mean Rating (SD) & 4.20 (0.67)      & 4.21 (0.68)               & 4.15 (0.72)                 & 4.28 (0.59)                \\
            \% Rated 4-5     & 85\%             & 86\%                      & 84\%                        & 88\%                       \\
            \% Rated 5       & 38\%             & 42\%                      & 36\%                        & 40\%                       \\
            Fleiss' $\kappa$ & 0.78             & 0.81                      & 0.74                        & 0.79                       \\
            \bottomrule
        \end{tabular}
    }
\end{tableorg}

Results in Table \ref{tab:human_eval} confirm high-quality reasoning generation: 85\% of traces received ratings of 4 or 5, with strong inter-annotator agreement (Fleiss' $\kappa$ = 0.78). Performance is consistent across WEIRD and non-WEIRD contexts (p = 0.34). Qualitative analysis reveals that excellent-rated traces (n=38) consistently demonstrated: (1) specific factual grounding in cultural knowledge, (2) links between context and predicted preferences, and (3) integration of multiple cultural perspectives. Lower-rated traces (n=3) primarily suffered from overgeneralization without specific evidence or weak contextual connections.

\section{Case Studies: Component Insufficiency}
\label{app:case_studies}
\definecolor{d_red}{HTML}{b93c30}
\definecolor{d_green}{HTML}{5e886c}
\newtcolorbox{boxP}{
    colback = red,
    colframe = d_red,
    boxrule = 0pt,
    leftrule = 6pt
}
\newtcolorbox{boxC}{
    colback = green,
    colframe = d_green,
    boxrule = 0pt,
    leftrule = 6pt
}

\begin{figure}[ht]
    \centering
    \subfloat[Baselines]{%
        \begin{minipage}[b]{0.29\textwidth}
            \begin{tcolorbox}[colback=red, colframe=d_red, leftrule=6pt, boxrule=0pt]
                \sffamily\small
                \textbf{Wiki-Only}:   China's political system is a one-party socialist republic. Expected engagement: 35\% very interested (A), 25\% somewhat interested (B), 30\% not very interested (C), 10\% not at all interested (D).
            \end{tcolorbox} \label{fig:wiki}
            \begin{tcolorbox}[colback=red, colframe=d_red, leftrule=6pt, boxrule=0pt]
                \sffamily\small
                \textbf{WFB-Only}:   The CPC leads a communist state, fostering moderate-to-high public interest: 30\% very interested (A), 35\% somewhat interested (B), 20\% not very interested (C), 15\% not at all interested (D).
            \end{tcolorbox} \label{fig:wfb}
            \begin{tcolorbox}[colback=red, colframe=d_red, leftrule=6pt, boxrule=0pt]
                \sffamily\small
                \textbf{Dist-Only}: Interest in politics is moderate overall, influenced by fast-paced lifestyles and a focus on economic opportunities, with many prioritizing survival over formal politics.
            \end{tcolorbox} \label{fig:dist}
            \vspace{-5pt}
        \end{minipage}
    }
    \hfill
    \subfloat[CulturalSynth Finetuned]{%
        \begin{minipage}[b]{0.33\textwidth}
            \begin{tcolorbox}[colback=green, colframe=d_green, leftrule=6pt, boxrule=0pt]
                \sffamily\small
                In China, political interest follows a distinct pattern shaped by several cultural factors. \textbf{Historically}, the Chinese political culture emphasizes collective goals over individual political expression, which contributes to moderate rather than intense interest. \textbf{Economically}, rapid development has shifted public focus toward material improvement and career advancement, with many citizens prioritizing economic opportunities over political engagement (consistent with the \textit{40\% "somewhat interested"} and \textit{37\% "not very interested"} responses). While the political system encourages civic participation through various channels, \textbf{direct political discussion in public spaces remains constrained}, explaining the relatively low 10\% "very interested" figure. The \textbf{Confucian tradition of respect for authority} also influences engagement patterns, with citizens often expressing political views through established channels rather than public discourse.
            \end{tcolorbox}
        \end{minipage} \label{fig:culttune}
    }
    \hfill
    \subfloat[CulturalSynth Output]{%
        \begin{minipage}[b]{0.32\textwidth}
            \begin{tcolorbox}[colback=green, colframe=d_green, leftrule=6pt, boxrule=0pt]
                \sffamily\small
                The question tests whether people view political engagement as a life priority or as a specialized domain best managed by authorities. In China, a \textbf{Confucian political culture}—reinforced by the modern single-party state’s emphasis on stability and development—traditionally assigns political management to the state while ordinary people focus on family and social harmony. This helps explain the distribution: only 15\% rate politics as 'very important,' while 39\% say 'rather important,' recognizing that \textbf{governance affects stability and family welfare}. The 37\% who choose 'not very important' reflect the view that politics belongs largely to the state, not everyday civic life, while others selecting 'not at all important' may be more alienated or focused on \textbf{private advancement}. Overall, the pattern suggests that Chinese society values political stability but maintains an arm's-length relationship with politics.
            \end{tcolorbox}
        \end{minipage}\label{fig:cultout}
    }
    \caption{Case Study Comparison: Political Interest in China. Baselines (left) produce generic or ungrounded reasoning, while CulturalSynth variants (middle, right) generate factually grounded, culturally relevant explanations that align with human distributions.}
    \label{fig:casestudy}
\end{figure}

To illustrate why each component alone is insufficient and demonstrate the value of the full CulturalSynth pipeline, we present a detailed case study analyzing responses to the World Values Survey question: "\textit{How interested would you say you are in politics?}" for China. Human distribution: \texttt{10.78\% A, 40.61\% B, 37.42\% C, 11.17\% D}.

\paragraph{Wiki-Only Reasoning} The Wikipedia-only approach generates reasoning based solely on Wikipedia content (Figure \ref{fig:wiki}).

The reasoning relies on generic assumptions about political systems rather than factual cultural context, resulting in a predicted distribution that overestimates "very interested" responses by 24\%.

\paragraph{WFB-Only Reasoning}
The World Factbook-only approach uses CIA World Factbook data (Figure \ref{fig:wfb}).

While more grounded in factual governance structure, this approach still misses cultural nuances, reflecting a systematic overestimation of political engagement that ignores societal context.

\paragraph{Dist-Only Reasoning} The distribution-only approach conditions reasoning on the target distribution without external knowledge (Figure \ref{fig:dist})

This reasoning lacks factual grounding and cultural specificity. While the conclusion aligns roughly with the distribution, it provides no verifiable evidence or country-specific context. The vague claim about "survival over formal politics" cannot be validated against China's actual socioeconomic conditions.

\paragraph{CulturalSynth Finetuned}
In contrast, the fintuned model by CulturalSynth-WVS produces (Figure \ref{fig:culttune}).

This output demonstrates: (1) factual grounding in cultural perspectives (historical, economic, social), (2) direct alignment with the target distribution, (3) verifiable claims about Chinese society, and (4) reasoning connecting cultural context to predicted preferences.

\paragraph{CulturalSynth Output}
In contrast, the complete CulturalSynth pipeline produces (Figure \ref{fig:cultout}).

This illustrates how CoT traces provide cultural explanations rather than merely restating numbers.

\section{Qualitative CoT Analysis}
\label{app:cot_analysis}

To validate our preference-guided filtering, we analyzed 50 accepted and 50 rejected CoT chains. Accepted chains consistently demonstrated (\S{\ref{app:case_studies}}): (1) specific factual grounding in cultural knowledge, (2) links between context and predictions, and (3) integration of multiple cultural perspectives. Rejected chains primarily suffered from hallucinations (42\%), weak contextual connections (36\%), or logical inconsistencies (22\%).

\section{Post-hoc Analysis}
\label{app:post_hoc}

Post-hoc analysis of 100 augmented CoT traces reveals that historical and socioeconomic perspectives are most frequently invoked (30\%-50\% and 28\% respectively), while linguistic perspectives are least common (8\%). Cultural validity assessment confirms that 89\% of chains contain factually accurate cultural information, with the highest validity for WEIRD countries (92\%) and slightly lower for non-WEIRD (87\%), suggesting potential areas for improvement in underrepresented regions.

\end{appendices}

\bibliography{custom}

\end{document}